\documentclass[11pt]{article}

\newif\iffinalversion
\finalversiontrue

\usepackage{caesura}

\iffinalversion
  
\else
  
\fi

\newcommand{\caesura}{\textsc{Caesura}}

\newcommand{\nParamsPT}{515\,M}      %
\newcommand{\nParamsSII}{621\,M}     %
\newcommand{\nParamsSIIbpe}{618\,M}  %

\newcommand{\hPTencoded}{100\,k}     %
\newcommand{\hPTencodedM}{96\,k}    %
\newcommand{\hPTsources}{94.6\,k}    %
\newcommand{\hPTepoch}{83\,k}        %
\newcommand{\hPTtrained}{82\,k}      %
\newcommand{\hPTwall}{44}            %
\newcommand{\hSII}{7\,053}           %
\newcommand{\nSIIitems}{3.88\,M}     %
\newcommand{\nSIIctx}{555\,k}        %
\newcommand{\nSIIval}{75\,k}         %
\newcommand{\nLively}{1.47\,M}       %

\newcommand{\stepsPT}{14.3\,k}       %
\newcommand{\stepsSII}{39.6\,k}      %
\newcommand{\stepsPhon}{5.9\,k}      %
\newcommand{\stepsNorm}{500}         %
\newcommand{\stepsLively}{3\,k}      %
\newcommand{\stepsPrompt}{500}       %
\newcommand{\stepsLevels}{3\,k}      %

\newcommand{\nLevelClips}{287\,k}    %
\newcommand{\lvlThresh}{6.67}        %
\newcommand{\lvlShareZero}{82.9}     %
\newcommand{\lvlShareOne}{8.9}       %
\newcommand{\lvlShareTwo}{8.2}       %

\newcommand{\ptCEheld}{2.976}        %
\newcommand{\ptCEstart}{3.569}       %
\newcommand{\ptMemoGap}{$-0.007$}    %
\newcommand{\ptCEunseen}{2.861}      %

\newcommand{\prmGain}{0.043}         %
\newcommand{\ctxGain}{0.002}         %
\newcommand{\ctxGainBase}{0.002}     %

\newcommand{\ttfaMed}{102}           %
\newcommand{\ttfaPninety}{125}      %
\newcommand{\msFrame}{28.2}          %
\newcommand{\rtfOne}{0.35}           %
\newcommand{\rtfFive}{0.49}          %
\newcommand{\msFrameNoG}{26.9}       %
\newcommand{\batchGain}{3.8}         %

\newcommand{\pauseNinetyOld}{1.2--1.7} %
\newcommand{\pauseNinetyRef}{0.7}    %
\newcommand{\pauseMaxOld}{2.8--3.8}  %

\newcommand{\fillValOurs}{0.78}      %
\newcommand{\fillValReal}{0.48}      %
\newcommand{\fillScriptOurs}{0.67}   %
\newcommand{\fillDefExt}{2.44}       %
\newcommand{\fillDefVal}{3.92}       %

\newcommand{\ablCEA}{2.114}          %
\newcommand{\ablCEB}{2.303}
\newcommand{\ablCEttsA}{2.040}       %
\newcommand{\ablCEttsB}{2.225}
\newcommand{\ablCEacA}{3.80}         %
\newcommand{\ablCEacB}{4.66}
\newcommand{\ablAccA}{0.438}         %
\newcommand{\ablAccB}{0.410}
\newcommand{\ablPrmA}{0.048}         %
\newcommand{\ablPrmB}{0.027}
\newcommand{\ablGapMid}{0.37}        %

\newcommand{\silCodes}{91}           %
\newcommand{\silCover}{53}           %
\newcommand{\silSpeech}{0.25}        %
\newcommand{\utmosOurs}{3.81}        %
\newcommand{\utmosOursRange}{3.74--3.89} %
\newcommand{\utmosEleven}{4.16}
\newcommand{\utmosOpenAI}{4.46}
\newcommand{\utmosValOurs}{3.19}     %
\newcommand{\utmosValReal}{2.95}     %

\newcommand{\werOursBestFive}{0.016} %
\newcommand{\werOursOne}{0.025}      %
\newcommand{\werOursDef}{0.056}      %
\newcommand{\werOursDefFive}{0.018}  %
\newcommand{\werNumOursDef}{0.153}   %
\newcommand{\werNumOursDefFive}{0.024}
\newcommand{\werNameOursDef}{0.24}   %
\newcommand{\werNameOursDefFive}{0.18}
\newcommand{\fzOursDefFive}{4.5}     %
\newcommand{\spwOursDefFive}{0.42}   %
\newcommand{\werEleven}{0.014}       %
\newcommand{\werOpenAI}{0.002}       %
\newcommand{\werNumOurs}{0.039}      %
\newcommand{\werNumOursOne}{0.041}
\newcommand{\werNumEleven}{0.048}
\newcommand{\werNumOpenAI}{0.012}
\newcommand{\werNameOurs}{0.24}      %
\newcommand{\werNameOursOne}{0.12}
\newcommand{\spwOurs}{0.40}          %
\newcommand{\spwOursOne}{0.40}
\newcommand{\spwOursDef}{0.44}       %
\newcommand{\spwEleven}{0.41}
\newcommand{\spwOpenAI}{0.41}
\newcommand{\fzOurs}{4.5}            %
\newcommand{\fzOursOne}{4.5}
\newcommand{\fzOursDef}{4.6}         %
\newcommand{\fzEleven}{5.9}
\newcommand{\fzOpenAI}{3.0}
\newcommand{\werValOurs}{0.041}      %
\newcommand{\fzValOurs}{0.94}        %

\pgfplotsset{
  kzplot/.style={
    axis line style={kzgrey, line width=0.5pt},
    tick style={kzgrey, line width=0.4pt},
    major tick length=2.5pt,
    tick label style={font=\sffamily\footnotesize, text=kzink},
    label style={font=\sffamily\footnotesize, text=kzink},
    legend style={font=\sffamily\footnotesize, draw=none, fill=none, text=kzink},
    legend cell align=left,
    /pgf/number format/assume math mode=true,
    /pgf/number format/1000 sep={\,},
    scaled ticks=false,
    axis x line*=bottom, axis y line*=left,
    grid style={kzaccentlight, line width=0.5pt},
    every node near coord/.append style={font=\sffamily\scriptsize, text=kzink},
  },
}

\title{Learning to Speak Before Learning to Read: Conversational Speech
Pretraining for Text-to-Speech}
\author{Bagzhan Karl}

\kztitle{Learning to Speak Before Learning to Read:\\
Conversational Speech Pretraining for Text-to-Speech}
\kzauthors{%
  \begin{tabular}[t]{@{}l@{}}
    Bagzhan Karl\\[-1pt]
    {\small\color{kzgrey}\href{mailto:bagzhankarl@manifestro.io}{bagzhankarl@manifestro.io}}
  \end{tabular}}
\kzaffil{Manifestro}
\kzlinks{%
  \href{https://github.com/Manifestro/caesura}{Code}%
  \quad\textperiodcentered\quad
  \href{https://huggingface.co/manifestro/caesura-0.6B}{Model}%
  \quad\textperiodcentered\quad
  \href{https://huggingface.co/manifestro/caesura-0.5B-pretrain}{Pretrained}%
  \quad\textperiodcentered\quad\href{https://manifestro.io/models/caesura}{Demo}}

\begin{document}
\kzmaketitle

\begin{abstract}
Most text-to-speech systems are trained on read speech and sound like it:
even, clean and a little too perfect. People talking to each other pause,
hesitate, speed up and change pitch, and these habits are learned most
easily from conversation, which rarely comes with transcripts. We present
\caesura{}, an English text-to-speech model built in two stages. First, a
\nParamsPT{} speech language model with a looped temporal transformer is
pretrained without any text on about \hPTencodedM{} hours of conversational
speech, represented as Mimi codec tokens. Second, the same model is taught
to read: the script, a voice prompt and an optional turn of the other
speaker are placed before the target speech in one sequence, and the model
is fine-tuned on \hSII{} hours of transcribed speech. New inputs start at
zero, so fine-tuning begins exactly from the pretrained model. With equal
reading budgets, starting from the pretrained model gives a validation
loss 0.19 nats lower on the first codebook and 0.86 nats lower on the
acoustic codebooks than starting from scratch, and predicted naturalness
(UTMOS) 0.9 higher, although single takes are not read more accurately.
We find that text
normalisation, not phoneme input or model changes, fixes most reading
errors on hard words; that the model reads with a tempo close to real
speech and adds fillers on its own; and that the voice prompt is used
strongly while the other speaker's turn is hardly used, so the reply does
not yet take its manner from it. A manner level from calm to lively,
with guidance at inference, sets how many fillers the model adds. On a 30-text comparison set,
with the best of five takes chosen by a different recogniser than the one
that scores it and no manner level, \caesura{} reaches a word error rate of
\werOursBestFive{} (\werOursOne{} with a single take), against
\werEleven{} and \werOpenAI{} for single takes of two commercial systems,
at the same speaking rate. We also report what did not work, including an
earlier line built on a full-duplex dialogue model. Code and weights are
released under Apache-2.0.
\end{abstract}

\section{Introduction}
\label{sec:intro}

Speech synthesis has become very good at reading. Codec language models
predict discrete audio tokens after a text prompt
\citep{wang2023valle} and copy a voice from a few seconds of audio. Most of
them still learn to speak mainly from read or carefully produced speech,
and it shows. Pauses fall at commas, the pitch rises and falls in a regular
pattern, and nobody hesitates.

Conversation is different. A pause before a word shows that the speaker is
choosing it, a faster phrase shows that it is obvious, and an ``um'' keeps
the turn while the speaker thinks. These habits are what makes speech sound
spoken rather than read. They are learned best from conversation, and large
amounts of conversational audio exist: podcasts, interviews and talk
shows. Very little of it has transcripts, and transcribing it automatically
loses exactly the details we want, such as fillers, restarts and the timing
of pauses.

\caesura{} takes the obvious route around this. A speech language model is
first pretrained on conversational audio with no text at all, so it learns
how people sound and how they time their speech. It is then taught to read
with a much smaller amount of transcribed speech. The pretrained model is
the starting point, not a feature extractor: every input added for
reading starts at zero, so on the first step of fine-tuning the model
behaves exactly as it did after pretraining.

This is not the first design we tried. An earlier version of \caesura{}
(v0.1, Section~\ref{sec:negative}) was built on a full-duplex dialogue
model and read through a word cursor and cross-attention to a phoneme
script. It worked, but it needed a word-level alignment for every training
clip and inherited a model that was not designed for reading. The design
in this paper is simpler: one sequence, one loss, no alignment.

\begin{kzhighlights}
{\sffamily\bfseries\color{kzaccent}Contributions}
\begin{itemize}
  \item A two-stage recipe: text-free pretraining of a \nParamsPT{} looped
        transformer on about \hPTencodedM{} hours of conversational speech,
        then reading as a prefix language model over
        [context turn, voice prompt, text, target], with zero-initialised
        new inputs (Sections~\ref{sec:model}--\ref{sec:data}).
  \item Evidence that the text-free model learns without memorising:
        held-out loss falls to the end of one epoch, and the loss gap between
        seen and unseen sources stays at zero (Section~\ref{sec:data}).
  \item A controlled ablation of pretraining: the same reading stage from
        the pretrained model and from scratch, with equal budgets: it
        clearly improves naturalness, but not the accuracy of single takes
        (Section~\ref{sec:abl-pretrain}).
  \item Ablations of the reading stage: text normalisation, phoneme input,
        masking of word tokens and fine-tuning on lively speech, with
        their effect on hard words, tempo and pitch range
        (Section~\ref{sec:experiments}).
  \item A manner level (calm to lively), labelled from verbatim
        transcripts, and guidance on it at inference, which makes the
        level work in a calm house voice (Section~\ref{sec:levels}).
  \item A comparison with two commercial systems on the same texts, with
        the take selection and the scoring done by different recognisers,
        and an honest list of what did not work (Sections~\ref{sec:experiments}
        and~\ref{sec:negative}).
\end{itemize}
\end{kzhighlights}

\section{Related work}
\label{sec:related}

\paragraph{Codec language models for speech synthesis.}
VALL-E \citep{wang2023valle} showed that a language model over neural codec
tokens, prompted with a phoneme sequence and a short recording, can
synthesise speech in an unseen voice. \caesura{} uses the same prefix
formulation, with BPE text and per-word phonemes instead of phonemes alone,
and with an optional turn of another speaker in the prefix. It differs in
where the model comes from: the audio model is pretrained first, on
conversation and without text, and the text is added later.

Recent open systems take other routes. CosyVoice \citep{du2024cosyvoice}
generates supervised semantic tokens with a language model and turns them
into speech with conditional flow matching; CosyVoice~2
\citep{du2024cosyvoice2} initialises that language model from a pretrained
text LLM. \caesura{} makes the opposite choice: its backbone is pretrained
on speech, not on text. F5-TTS \citep{chen2024f5tts} is fully
non-autoregressive, a flow-matching diffusion transformer that pads the text
to the length of the speech and needs no duration model or alignment.

Closest to \caesura{} are models that aim at conversational rather than
read speech. CSM \citep{sesame2025csm} also works on Mimi tokens with a
backbone for the first codebook and a smaller decoder for the rest, and
conditions on the history of the conversation; it is trained on
interleaved text and audio from the start, whereas \caesura{} learns audio
alone first and adds text only in the reading stage. Dia
\citep{narilabs2025dia} generates a whole two-speaker dialogue from a
transcript with speaker tags and produces laughter and other non-verbal
sounds when the transcript asks for them. \caesura{} speaks one speaker at a
time and is not told where fillers go: it places them from what it learned
in conversation (Section~\ref{sec:experiments}).

\paragraph{Speech language models and dialogue.}
Text-free spoken language models learn speech from audio alone; dGSLM
\citep{nguyen2023dgslm} models two-channel conversation, and Moshi
\citep{defossez2024moshi} is a full-duplex dialogue model built on the Mimi
codec, which \caesura{} also uses. Mimi produces 12.5 frames per second; we
use its first 8 codebooks, and model them with a temporal transformer over
frames and a small depth transformer over codebooks within a frame, as in
Moshi.

\paragraph{Looped transformers.}
Reusing the same layers several times, with the input injected at each
pass, gives more computation per parameter
\citep{dehghani2019universal,geiping2025recurrent}. The temporal
transformer of \caesura{} has two input layers, a core of four layers
applied four times and two output layers: 8 distinct layers, 20 layer
applications.

\section{Model}
\label{sec:model}

\subsection{Audio representation}
Speech is encoded with the Mimi codec \citep{defossez2024moshi} at 24\,kHz
into 12.5 frames per second. We store all 32 codebooks and model the first
8. Codebook~0 carries most of the content; codebooks 1--7 add acoustic
detail. As in Moshi, the acoustic codebooks are delayed by one frame: in the
model's sequence, frame $t$ holds codebook~0 of frame $t$ and codebooks
1--7 of frame $t-1$. Each codebook has 2\,048 codes plus two special
tokens: GAP, which marks a jump in time between two clips of the same
recording (and is predicted), and BOS, an input-only start token.

\subsection{Speech language model}
\begin{figure*}[t]
  \centering
  \resizebox{\linewidth}{!}{\begin{tikzpicture}[
    font=\sffamily\small,
    >={Stealth[length=2mm]},
    blk/.style={draw=kzaccent, line width=0.7pt, fill=white, rounded corners=2pt,
                align=center, minimum height=12mm, inner sep=3pt},
    core/.style={blk, fill=kzaccentlight},
    io/.style={draw=kzbase, fill=kzpaper, rounded corners=2pt, align=center,
               minimum height=10mm, inner sep=3pt, font=\sffamily\scriptsize},
    arr/.style={->, draw=kzink, line width=0.6pt},
    lbl/.style={font=\sffamily\scriptsize, text=kzgrey, align=center},
    grp/.style={draw=kzbase, dashed, rounded corners=4pt, inner sep=6pt}
  ]
  \node[io, minimum width=17mm] (in) {frame $t$\\$\sum_{k=0}^{7}\mathrm{emb}_k(c_t^k)$};
  \node[blk, right=6mm of in, minimum width=15mm] (pre) {prelude\\{\scriptsize 2 layers}};
  \node[blk, right=7mm of pre, minimum width=14mm] (ad) {adapter\\{\scriptsize $[h,\,e]$}};
  \node[core, right=5mm of ad, minimum width=20mm] (core) {core\\{\scriptsize 4 layers}};
  \node[blk, right=9mm of core, minimum width=15mm] (coda) {coda\\{\scriptsize 2 layers}};

  \draw[arr] (in) -- (pre);
  \draw[arr] (pre) -- node[lbl, above] {$e$} (ad);
  \draw[arr] (ad) -- (core);
  \draw[arr] (core) -- node[lbl, above] {} (coda);
  \draw[arr, kzaccent] (core.north) -- ++(0,5mm) -| node[lbl, pos=0.25, above, text=kzaccent]
    {repeat $\times$4, state $h$} (ad.north);
  \draw[arr, kzgrey, dashed] ($(pre.east)+(3.5mm,0)$) |- ($(ad.south)+(0,-5mm)$) -- (ad.south);
  \node[lbl, below=6mm of ad] {input injected on every loop};

  \node[grp, fit=(pre)(ad)(core)(coda), inner ysep=12mm, yshift=1mm] (tg) {};
  \node[lbl, anchor=south west, text=kzaccent] at (tg.north west)
    {\bfseries temporal transformer: width 2\,048, 16 heads (GQA, 4 KV), SwiGLU 5\,632, RoPE, QK-norm; causal over frames};

  \node[io, right=15mm of coda, yshift=9mm, minimum width=18mm] (c0) {codebook 0\\of frame $t{+}1$};
  \node[blk, right=15mm of coda, yshift=-12mm, minimum width=18mm] (depth)
    {depth\\transformer\\{\scriptsize 6 $\times$ 1\,024}};
  \node[io, right=6mm of depth, minimum width=16mm] (ck) {codebooks\\1--7, one\\by one};
  \draw[arr] (coda.east) -- ++(3mm,0) |- node[lbl, pos=0.75, above] {linear} (c0.west);
  \draw[arr] (coda.east) -- ++(3mm,0) |- node[lbl, pos=0.75, below] {$h_t$} (depth.west);
  \draw[arr] (c0.south) -- node[lbl, right] {$c^0$} (depth.north);
  \draw[arr] (depth) -- (ck);
  \draw[arr, kzgrey] (ck.south) -- ++(0,-4mm) -| node[lbl, pos=0.25, below] {previous codebooks} (depth.south);
\end{tikzpicture}}
  \caption{The speech language model. For each frame, a looped temporal
  transformer reads the sum of the frame's 8 codebook embeddings: two
  prelude layers, a core of four layers applied four times (an adapter
  combines the current state $h$ with the prelude output $e$ before every
  pass), and two coda layers; 8 distinct layers, 20 layer applications. A
  linear head predicts codebook~0 of the next frame, and a depth transformer
  predicts codebooks 1--7 one after another from the temporal state and the
  codebooks before them. Acoustic codebooks are delayed by one frame.}
  \label{fig:arch}
\end{figure*}
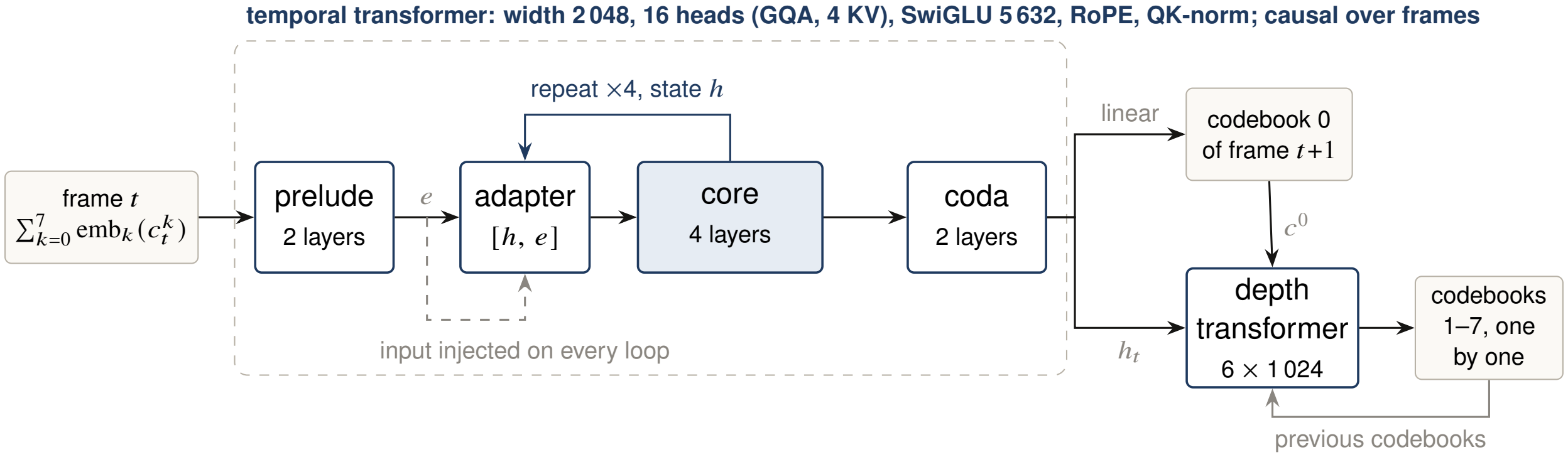

The model has two parts (\cref{fig:arch}).

\paragraph{Temporal transformer.}
The input of a frame is the sum of the embeddings of its 8 codes. A
looped transformer \citep{dehghani2019universal,geiping2025recurrent}
processes the frames causally: two \emph{prelude} layers, a \emph{core} of
four layers applied four times, and two \emph{coda} layers. At every pass of
the core, an adapter combines the current state with the prelude output, so
the input is injected again on each loop. Layers have width 2\,048, 16
attention heads with grouped-query attention over 4 key/value heads
\citep{ainslie2023gqa}, SwiGLU feed-forward layers of width 5\,632
\citep{shazeer2020glu}, rotary positions \citep{su2021roformer}, RMSNorm
and QK-norm. A linear head on the temporal output predicts codebook~0 of
the next frame.

\paragraph{Depth transformer.}
A small transformer (6 layers, width 1\,024, 16 heads) predicts codebooks
1--7 of a frame one after another, from the temporal state and the
codebooks before them, as in Moshi.

\paragraph{Loss.}
Cross-entropy on codebook~0 plus 0.15 times the sum of the cross-entropies
of codebooks 1--7, and a z-loss of $10^{-4}$ on the logits. The pretrained
model has \nParamsPT{} parameters.

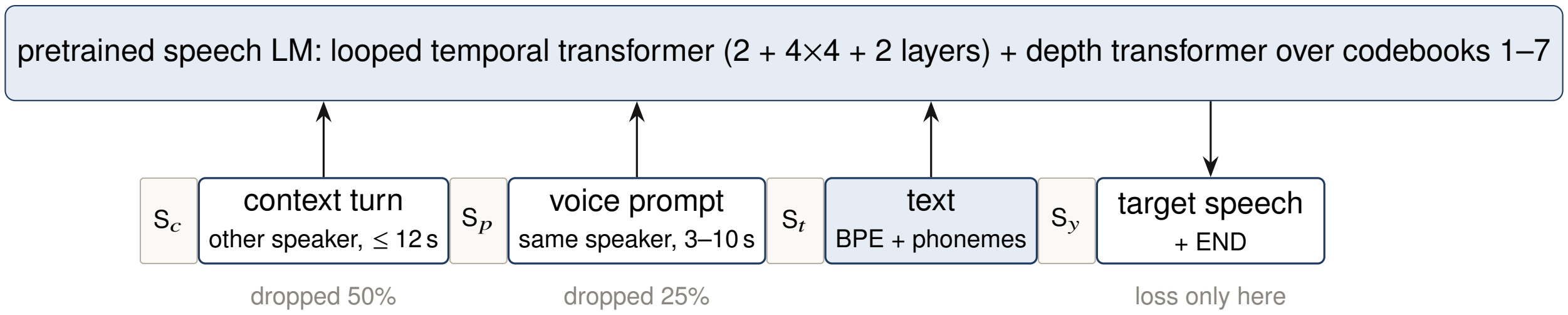
\begin{figure}[t]
  \centering
  \begin{tikzpicture}[
      font=\sffamily\small,
      >={Stealth[length=2.2mm]},
      piece/.style={draw=kzaccent, line width=0.6pt, rounded corners=2pt,
                    minimum height=9mm, align=center, inner sep=3pt},
      sep/.style={draw=kzbase, fill=kzpaper, rounded corners=1pt,
                  minimum height=9mm, minimum width=6mm, inner sep=1pt,
                  font=\sffamily\scriptsize},
      lbl/.style={font=\sffamily\scriptsize, text=kzgrey, align=center},
      arr/.style={->, draw=kzink, line width=0.6pt}
    ]
    \node[sep] (s0) {S$_c$};
    \node[piece, right=0mm of s0, minimum width=24mm, fill=white] (ctx)
      {context turn\\[-1pt]{\scriptsize other speaker, $\leq$\,12\,s}};
    \node[sep, right=0mm of ctx] (s1) {S$_p$};
    \node[piece, right=0mm of s1, minimum width=22mm, fill=white] (prm)
      {voice prompt\\[-1pt]{\scriptsize same speaker, 3--10\,s}};
    \node[sep, right=0mm of prm] (s2) {S$_t$};
    \node[piece, right=0mm of s2, minimum width=20mm, fill=kzaccentlight] (txt)
      {text\\[-1pt]{\scriptsize BPE + phonemes}};
    \node[sep, right=0mm of txt] (s3) {S$_y$};
    \node[piece, right=0mm of s3, minimum width=24mm, fill=white] (tgt)
      {target speech\\[-1pt]{\scriptsize + END}};

    \node[lbl, below=1mm of ctx] {dropped 50\%};
    \node[lbl, below=1mm of prm] {dropped 25\%};
    \node[lbl, below=1mm of tgt] {loss only here};

    \node[draw=kzaccent, fill=kzaccentlight, rounded corners=3pt,
          minimum width=118mm, minimum height=10mm, align=center,
          above=8mm of $(prm.north)!0.5!(txt.north)$] (lm)
      {pretrained speech LM: looped temporal transformer (2 + 4$\times$4 + 2 layers)
       + depth transformer over codebooks 1--7};
    \draw[arr] ($(ctx.north)+(0,0)$) -- ($(ctx.north)+(0,8mm)$);
    \draw[arr] (prm.north) -- ($(prm.north)+(0,8mm)$);
    \draw[arr] (txt.north) -- ($(txt.north)+(0,8mm)$);
    \draw[arr] ($(tgt.north)+(0,8mm)$) -- (tgt.north);
  \end{tikzpicture}
  \caption{Reading as a prefix language model. Audio pieces are Mimi codes
  (8 codebooks, 12.5\,Hz) and enter the pretrained model as in pretraining;
  text positions take a token embedding, to which a zero-initialised
  phoneme encoder adds the phonemes of the token's word. Separator
  positions (S) take a learned vector per piece type, and every position
  adds a zero-initialised piece-type embedding, so at the first step of
  fine-tuning the audio positions see exactly what the pretrained model
  saw.}
  \label{fig:model}
\end{figure}

\subsection{Reading as a prefix language model}
To read, the model receives one sequence (\cref{fig:model}):
\begin{center}
\small\sffamily
[S$_c$] context turn [S$_p$] voice prompt [S$_t$] text [S$_y$] target speech [END]
\end{center}
The \emph{context turn} is a turn of another speaker; the \emph{voice
prompt} is a different clip of the target speaker; the \emph{text} is the
transcript of the target. Context and prompt are optional. Audio pieces are
delayed as in pretraining. Text positions take a GPT-2 BPE token embedding
\citep{radford2019gpt2} (vocabulary 50\,257), separator positions a learned
vector per piece type, and every position adds a piece-type embedding that
starts at zero. The loss is the pretraining loss on the target piece only.
END is the GAP token on codebook~0 after the last frame of the target.

\paragraph{Phonemes.}
BPE tokens do not say how a rare word is pronounced. In the final recipe,
each text token also reads the phonemes of its word (from the CMU pronouncing
dictionary \citep{cmudict}, with the g2pE model \citep{g2pE2019} for unknown
words, up to 24 phonemes): a two-layer transformer of width 256 encodes them, and its mean
is projected and added to the token embedding. The projection starts at
zero, so a model with phonemes starts exactly as the model without them.

\paragraph{Manner level.}
The released model also takes a manner level, 0 (calm), 1 or 2 (lively),
from how many fillers and repetitions the target contains
(Section~\ref{sec:data}). A learned vector per level, starting at zero,
is added to the separator before the target speech; without a level the
separator is left as it is.

\paragraph{Zero-initialised additions.}
Nothing in the pretrained model is frozen. New parameters (text and
separator embeddings, piece types, phoneme encoder) are trained with a
learning rate six times higher than the pretrained ones in the main run. With all
additions starting at zero, the model at step~0 is the pretrained model
followed by a text it does not yet attend to.

\subsection{Inference}
\paragraph{Sampling.}
Codebook~0 and the acoustic codebooks are sampled at temperature 0.8 with
top-$k$ 250 (the settings of all reported results). Generation stops at
END or at a frame limit. A key/value cache
keeps one slot per layer application, so the looped core costs four cache
entries per frame.

\paragraph{Level guidance.}
Because the level is dropped in training, the same model also predicts
without it. At inference, both predictions are made at every step and
their logits are combined as $u + g\,(c - u)$ on every codebook, where
$c$ is conditioned on the level, $u$ is not, and $g \ge 1$ strengthens the
level; the takes with and without the level run in one batch. The
released default is level~1 with $g{=}3$, in the manner of
classifier-free guidance \citep{ho2022cfg}.

\paragraph{Long texts.}
Text is split at sentence ends into pieces of at most 25 words. Each piece
is generated as a continuation of the previous piece's audio, so voice and
tempo carry over without a new prompt.

\paragraph{Best of $N$.}
Optionally (the default is a single take), $N$ takes of every piece are generated in one batch and the
take that a speech recogniser (Whisper large-v3-turbo,
\citealp{radford2023whisper}) transcribes closest to the piece's text is
kept; the next piece continues from it. All reported word error rates are
measured with a different recogniser (Whisper large-v3), so the selection
does not optimise the metric directly.

\paragraph{Text normalisation.}
Before synthesis, numbers, dates and abbreviations are written out in words
and casing is unified. The same normalisation is applied to the training
transcripts in the final recipe (Section~\ref{sec:data}).

\section{Data and training}
\label{sec:data}

We describe the training data by type and amount only and do not name the
sources. All audio is English.

\subsection{Text-free pretraining}

\paragraph{Data.}
About \hPTencoded{} hours of conversational speech (mostly podcasts with
two or more speakers) were encoded into Mimi codes from the original
recordings; the audio itself was not stored. Most of these recordings are
narrow-band in practice: the median 99\% spectral roll-off is 5.2\,kHz,
and 86\% of the clips roll off below 8\,kHz. To keep a few large
sources from dominating, the hours taken from each source were capped. One
source in a hundred was held out entirely for evaluation. After failed
downloads and removal of overlapping clips, about \hPTencodedM{} hours
remain, \hPTsources{} of them in training sources. One epoch of
2\,048-frame windows covers \hPTepoch{} hours, since windows are cut at
random offsets and episode edges are dropped; the checkpoint we use was
taken at step 14\,000 and has seen about \hPTtrained{} hours.

\paragraph{Training.}
Windows of 2\,048 frames (164\,s) are cut from consecutive clips of the
same recording, with a GAP token at each jump in time. The model is
trained from scratch for one epoch (\stepsPT{} steps, batch 128 windows)
with AdamW at a peak learning rate of $3\cdot10^{-4}$, a warm-up--stable--decay
schedule with the decay over the last 15\% of steps, bf16 and the z-loss.
Training ran on one RTX PRO 6000 (96\,GB) at about 11\,s per step and
took about \hPTwall{} hours.

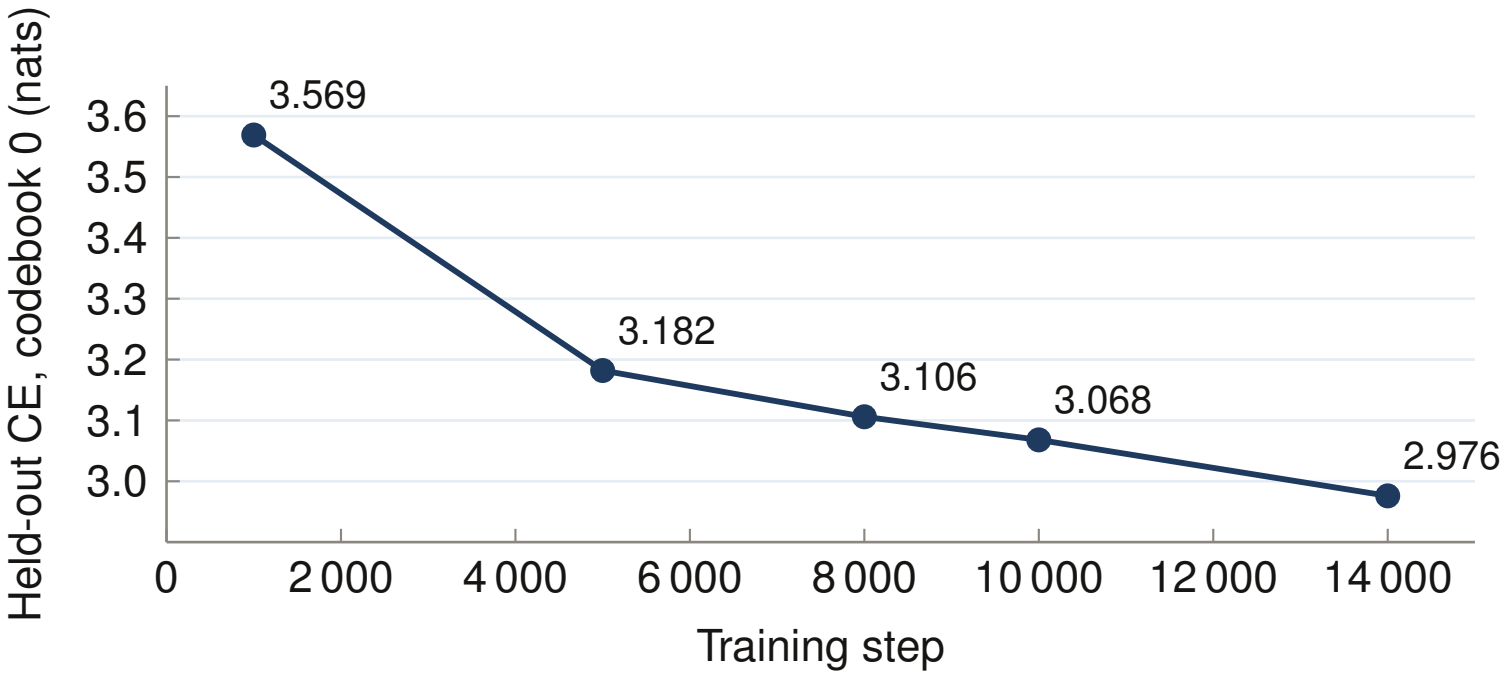
\begin{figure}[t]
  \centering
  \sffamily
  \begin{tikzpicture}
\begin{axis}[
  kzplot,
  width=0.62\linewidth, height=4.6cm,
  xmin=0, xmax=15000, ymin=2.9, ymax=3.65,
  xtick={0,2000,4000,6000,8000,10000,12000,14000},
  xticklabel style={/pgf/number format/fixed},
  ytick={3.0,3.1,3.2,3.3,3.4,3.5,3.6},
  yticklabel style={/pgf/number format/fixed, /pgf/number format/precision=1,
    /pgf/number format/fixed zerofill},
  ymajorgrids,
  xlabel={Training step},
  ylabel={Held-out CE, codebook 0 (nats)},
  point meta=explicit symbolic,
  nodes near coords,
  nodes near coords align={anchor=south west, xshift=-1pt, yshift=1pt},
  clip=false,
]
\addplot[kzaccent, line width=1.1pt, mark=*, mark size=1.8pt,
  mark options={fill=kzaccent, draw=kzaccent}]
  coordinates {(1000,3.569)[3.569] (5000,3.182)[3.182] (8000,3.106)[3.106]
               (10000,3.068)[3.068] (14000,2.976)[2.976]};
\end{axis}
\end{tikzpicture}
  \caption{Text-free pretraining. Codebook-0 cross-entropy on sources held
  out of training, at the five evaluations recorded during the single
  epoch (lower is better).}
  \label{fig:pretrain}
\end{figure}

\paragraph{Result.}
Codebook-0 cross-entropy on the held-out sources fell monotonically from
\ptCEstart{} at step 1\,000 to \ptCEheld{} at step 14\,000 and was still
falling at the end of the epoch (\cref{fig:pretrain}). The difference
between held-out and seen sources (memorisation gap) stayed at
\ptMemoGap{}. On 20-second windows from a spontaneous-speech corpus that
was not used in pretraining the cross-entropy was \ptCEunseen{}. The curve
had not flattened: the limit was one epoch of data, not model size.

\subsection{Reading stage}

\paragraph{Data.}
\hSII{} hours of transcribed English speech, \nSIIitems{} target clips,
from two kinds of sources: spontaneous speech from podcasts and spoken
content from online video. Every target and every voice prompt holds a
single speaker. Prompts are other clips of the same speaker, linked by a
speaker embedding \citep{chen2022wavlm} with cosine similarity at least
0.86. \nSIIctx{} targets also have a context turn of a different speaker
(cosine at most 0.70): the previous turn of the conversation where there is
one, otherwise a clip of another speaker matched in manner. Validation
uses \nSIIval{} clips from recordings not seen in training. Targets are
1.5--15\,s long with a non-empty transcript of at most 400 characters;
prompts are 3--10\,s, taken from a non-adjacent segment of the same
recording (of the five closest by speaker embedding, the one nearest to
6\,s); context turns are cut to their last 12\,s. Beyond the curated subset
that one source provides, we applied no language, music or quality
filters. Both sources are 16\,kHz (at most 8\,kHz of bandwidth) and were
resampled to 24\,kHz before encoding, with no restoration of the upper
band. Transcripts are those distributed with the sources; we did not
re-transcribe or cross-check them, and they do not mark every filler.

\paragraph{Lively subset.}
We select clips that sound like live talk rather than a reading or a
lecture: clips labelled with a non-neutral emotion or high arousal, and
clips whose transcripts read as talk (at least 18\% pronouns, discourse
words or contractions, or at least 10\% together with a question or an
exclamation). This keeps \nLively{} of the \nSIIitems{} clips.

\paragraph{Manner levels.}
Source transcripts rarely mark fillers (0.15--0.23 per 100 words), so we
label manner from the audio. \nLevelClips{} target clips are transcribed
verbatim by Whisper large-v3-turbo prompted to keep disfluencies, which
finds about 1.0 filler and 0.3--0.4 repetitions per 100 words. With $d$
the number of fillers and repetitions per 100 words, a clip is level~0 if
$d = 0$, level~1 if $0 < d < \lvlThresh{}$ (the median among clips with
any) and level~2 otherwise. This gives \lvlShareZero{}\,\%,
\lvlShareOne{}\,\% and \lvlShareTwo{}\,\% of clips.

\begin{figure}[t]
  \centering
  \sffamily
  \begin{tikzpicture}
\begin{axis}[
  kzplot,
  name=loss,
  width=0.56\linewidth, height=4.6cm,
  xmin=0, xmax=40000, ymin=5.95, ymax=6.6,
  restrict y to domain=5.9:6.6,
  xtick={0,10000,20000,30000,40000},
  xticklabel style={/pgf/number format/fixed},
  ytick={6.0,6.1,6.2,6.3,6.4,6.5,6.6},
  yticklabel style={/pgf/number format/fixed, /pgf/number format/precision=1,
    /pgf/number format/fixed zerofill},
  ymajorgrids,
  xlabel={Training step},
  ylabel={Training loss},
]
\draw[kzbase, dashed, line width=0.6pt] (axis cs:34000,5.95) -- (axis cs:34000,6.6);
\node[font=\sffamily\scriptsize, text=kzgrey, anchor=north east] at (axis cs:33600,6.58) {resume};
\addplot[kzaccent, line width=0.9pt] coordinates {(1,7.7552) (540,7.3330) (1180,6.5392) (1800,6.4788) (2440,6.3915) (3080,6.3903) (3720,6.3287) (4360,6.3122) (5000,6.3341) (5640,6.3445) (6280,6.3402) (6920,6.2869) (7560,6.2658) (8200,6.2578) (8840,6.2850) (9480,6.2594) (10120,6.2630) (10760,6.2513) (11400,6.2612) (12040,6.2276) (12680,6.2700) (13320,6.2161) (13960,6.2580) (14600,6.2233) (15240,6.2213) (15880,6.1971) (16520,6.2162) (17160,6.2455) (17800,6.1657) (18440,6.1950) (19080,6.1702) (19720,6.1898) (20360,6.2075) (21000,6.1643) (21640,6.1905) (22280,6.2089) (22920,6.1841) (23560,6.1881) (24200,6.1594) (24840,6.2184) (25480,6.1461) (26120,6.1976) (26760,6.1785) (27400,6.1671) (28040,6.1511) (28680,6.1825) (29320,6.1739) (29960,6.1685) (30600,6.1609) (31240,6.1623) (31880,6.2109) (32520,6.1399) (33160,6.0914) (33800,6.1337)};
\addplot[kzaccent, line width=0.9pt] coordinates {(34010,6.1238) (34140,6.1079) (34300,6.1448) (34460,6.1463) (34620,6.1595) (34780,6.0627) (34940,6.1083) (35100,6.1263) (35260,6.0835) (35400,6.1100) (35560,6.1373) (35720,6.1511) (35880,6.1163) (36040,6.0954) (36200,6.1125) (36360,6.0862) (36520,6.1019) (36680,6.0476) (36840,6.0690) (37000,6.1253) (37160,6.0855) (37320,6.0839) (37480,6.0820) (37640,6.1207) (37800,6.0807) (37960,6.0601) (38120,6.0748) (38280,6.0571) (38440,6.0644) (38600,6.0928) (38760,6.0367) (38920,6.0738) (39080,6.0610) (39240,6.0626) (39400,6.0525) (39560,5.9947)};
\end{axis}
\begin{axis}[
  kzplot,
  at={(loss.east)}, anchor=west, xshift=1.2cm,
  width=0.40\linewidth, height=4.6cm,
  xmin=1.99, xmax=2.105,
  xtick={2.00,2.02,2.04,2.06,2.08,2.10},
  xticklabel style={/pgf/number format/fixed, /pgf/number format/precision=2,
    /pgf/number format/fixed zerofill},
  ymin=0.5, ymax=4.5,
  ytick={1,2,3,4},
  yticklabels={none, no prompt, no context, full},
  xmajorgrids,
  xlabel={Validation CE, codebook 0},
  legend style={at={(0.5,1.02)}, anchor=south},
  legend columns=2,
  legend style={/tikz/every even column/.append style={column sep=8pt}},
]
\addplot[only marks, mark=o, mark size=2.2pt, kzgrey, line width=0.8pt]
  coordinates {(2.0947,1) (2.0864,2) (2.0430,3) (2.0415,4)};
\addlegendentry{step 34\,000}
\addplot[only marks, mark=*, mark size=2.2pt, kzaccent]
  coordinates {(2.0615,1) (2.0542,2) (2.0111,3) (2.0096,4)};
\addlegendentry{step 39\,613}
\end{axis}
\end{tikzpicture}
  \caption{Main reading-stage run (BPE text, one epoch). Left: training
  loss; the run was resumed from its step-34\,000 checkpoint (dashed line),
  and the first 1\,000 steps (loss 7.8 to 7.3) lie above the plotted range.
  Right: validation codebook-0 cross-entropy with both the voice prompt and
  the context turn (full), without one of them, or without both (none), at
  step 34\,000 and at the end of the epoch.}
  \label{fig:stage2}
\end{figure}
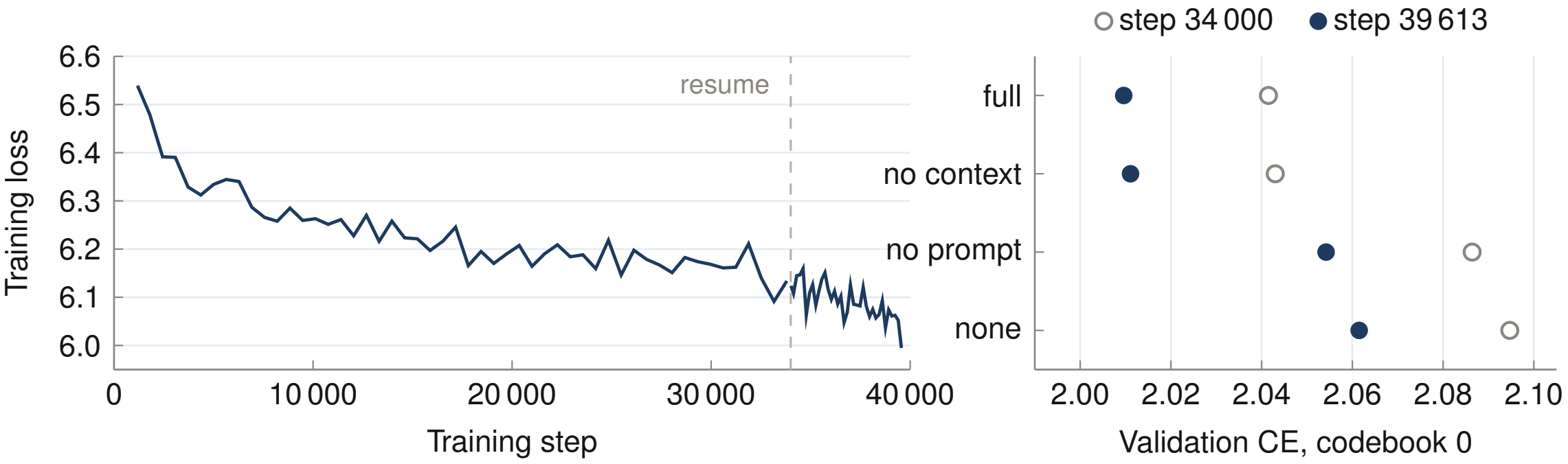

\paragraph{Training.}
\Cref{tab:recipe} lists the path to the released model. The main run
starts from the pretrained model and trains for one epoch (\stepsSII{}
steps, batch 96 sequences of up to 576 frames) with learning rates of
$3\cdot10^{-4}$ for new parameters and $5\cdot10^{-5}$ for pretrained ones,
300 warm-up steps, decay over the last 20\%, weight decay 0.1 and gradient
clipping at 1.0. Context and prompt are dropped independently with
probability 0.5 and 0.25, so the same model works with or without them.
\Cref{fig:stage2} shows the training loss of the main run and its
validation loss with and without these inputs.
Three short continuations follow: phonemes, text normalisation and lively
speech. Two more prepare the released model. First, half of the voice prompts
are distorted during training, so that a prompt recorded over a phone
line still carries the voice: the prompt is decoded, passed through at
least one of room reverberation (probability 0.35, RT60 0.2--0.7\,s),
white or pink noise (0.6, SNR 5--30\,dB), a band limit (0.6, low cut
60--300\,Hz, high cut 3.4--7\,kHz) and Opus coding (0.5, 12--32\,kbit/s),
and encoded again; the target stays clean. Second, the model is trained
on the \nLevelClips{} labelled clips only, with the manner level of each
target as input, new parameters at $2\cdot10^{-4}$, and the level dropped
with probability 0.2 so that the model also works without one. Prompt
distortion stays on in this run. All use a learning rate of $2\cdot10^{-5}$ for pretrained
parameters; new parameters get $3\cdot10^{-4}$ in the phoneme run and
$5\cdot10^{-5}$ in the other two. Each is selected by validation loss and by the reading bench of
Section~\ref{sec:experiments}.

\begin{table}[t]
  \centering
  \caption{Path to the released model. All runs on one RTX PRO 6000.
  Steps are those of the checkpoint used; text normalisation ran on a
  3\,000-step schedule, stopped early at 2\,500, and its best validation
  loss was at step 500; the prompt-distortion run likewise kept its step-500
  checkpoint.}
  \label{tab:recipe}
  \small
  \renewcommand{\arraystretch}{1.15}
  \begin{tabular}{@{}>{\raggedright\arraybackslash}p{0.36\linewidth}rr
                   >{\raggedright\arraybackslash}p{0.33\linewidth}@{}}
    \toprule
    \sffamily Stage & \sffamily Params & \sffamily Steps & \sffamily Data \\
    \midrule
    Text-free pretraining & \nParamsPT{} & \stepsPT{} & \hPTtrained{}\,h conversation \\
    Reading, BPE text & \nParamsSIIbpe{} & \stepsSII{} & \hSII{}\,h, one epoch \\
    + phoneme encoder & \nParamsSII{} & \stepsPhon{} & same \\
    + text normalisation & \nParamsSII{} & \stepsNorm{} & same, normalised \\
    + lively speech & \nParamsSII{} & \stepsLively{} & \nLively{} lively clips \\
    + prompt distortion & \nParamsSII{} & \stepsPrompt{} & same, distorted prompts \\
    \kzrow + manner levels & \nParamsSII{} & \stepsLevels{} & \nLevelClips{} labelled clips \\
    \bottomrule
  \end{tabular}
\end{table}

\section{Experiments}
\label{sec:experiments}

\subsection{Benchmark}
All systems speak the same texts with the same seeds in one fixed voice,
given as a short prompt, with long texts chained as in
Section~\ref{sec:model}. Three text sets are used, and every table names
its set:
\begin{itemize}
  \item \textbf{Comparison set}: 30 texts in seven categories (everyday
        talk, emotional, information, story, monologue, numbers, hard
        words), written for this comparison and spoken also by two
        commercial systems.
  \item \textbf{Names set}: 30 sentences with rare names and foreign
        words, each with the hard words marked; we report the share of
        marked words recognised correctly (\emph{hard recall}).
  \item \textbf{Held-out set}: 40 clips from validation recordings,
        resynthesised from their transcripts and compared with the real
        recordings passed through the codec. Real recordings have a word
        error rate of 0.103 here, mostly because spontaneous transcripts are
        hard for the recogniser.
\end{itemize}

\paragraph{Metrics.}
Word error rate (WER) by Whisper large-v3 \citep{radford2023whisper} with
English text normalisation; tempo in seconds per word on speech with
silence trimmed at the edges; pitch range as the standard deviation of F0
in semitones; predicted naturalness by UTMOS \citep{saeki2022utmos}.
All results are from one training seed and automatic measures.

\subsection{Does conversational pretraining help?}
\label{sec:abl-pretrain}
The central claim of this paper is that a model pretrained on
conversation without text is a better start for reading than no
pretraining at all. To test it, we ran the same reading stage twice with
the same data and the same short budget of 5\,000 steps (batch 96,
BPE text without phonemes, normalised text): once from the pretrained
model (A, learning rates $3\cdot10^{-4}$ for new and $5\cdot10^{-5}$ for
pretrained parameters, 300 warm-up steps, as in the main run) and once
from random initialisation (B, $3\cdot10^{-4}$ for all parameters,
1\,000 warm-up steps, as in pretraining). \Cref{tab:abl-pretrain} gives the
validation losses at the last step, which is also the best one in both
runs.

\begin{table}[t]
  \centering
  \caption{Reading stage from the pretrained model (A) and from random
  initialisation (B), 5\,000 steps each, validation set. Cross-entropy in
  nats; \emph{text only} means without voice prompt and context turn;
  prompt gain is the increase in codebook-0 cross-entropy when the voice
  prompt is removed. A starts from the last pretraining checkpoint
  (step 14\,248) rather than the one used elsewhere (14\,000).}
  \label{tab:abl-pretrain}
  \small
  \renewcommand{\arraystretch}{1.15}
  \begin{tabular}{@{}lccc@{}}
    \toprule
    & \sffamily A: pretrained & \sffamily B: from scratch & \sffamily A $-$ B \\
    \midrule
    Codebook-0 CE, all inputs & \best{\ablCEA{}} & \ablCEB{} & $-0.19$ \\
    Codebook-0 CE, text only & \best{\ablCEttsA{}} & \ablCEttsB{} & $-0.19$ \\
    Codebooks 1--7 CE & \best{\ablCEacA{}} & \ablCEacB{} & $-0.86$ \\
    Codebook-0 accuracy & \best{\ablAccA{}} & \ablAccB{} & $+0.028$ \\
    Voice-prompt gain & \best{\ablPrmA{}} & \ablPrmB{} & $+0.021$ \\
    \bottomrule
  \end{tabular}
\end{table}

With equal budgets, the pretrained start is ahead on every loss. The
gap in codebook-0 cross-entropy is 0.19 nats at the end (\ablGapMid{} at
3\,000 steps), and the gap on the acoustic codebooks is more than four
times larger, which fits the idea that pretraining mostly supplies how
speech sounds. The pretrained model also uses the voice prompt almost
twice as much. One caveat: at 5\,000 steps the loss of B was still
falling clearly, while A was close to a plateau, so a longer budget may
narrow the gap; the result holds for an equal, short budget.

Losses alone do not show that the speech is better read or sounds more
natural, so we ran both final checkpoints through the benchmark with the
settings of the released model where they apply (one take at $T{=}0.8$
and best of 5, no manner level, house voice, pause limit 0.56\,s for the
manner measures; \cref{tab:abl-pretrain-bench}). The picture is mixed.
Pretraining clearly improves how the speech sounds: UTMOS is 0.9 higher
on the comparison set and 0.75 higher on the held-out set. With five
takes it also reads better on held-out voices (WER 0.083 against 0.131)
and on rare names (hard recall 0.62 against 0.53). With a single take,
however, the model trained from scratch reads the comparison set better
(WER 0.084 against 0.154): five of the 30 single takes of the pretrained
model ran to the frame limit, against none from scratch. The ablation
therefore supports the claim that pretraining improves naturalness and,
with take selection, accuracy on unseen voices; it does not show that
pretraining makes single takes more accurate. Both models are early
checkpoints, far from the released model (comparison-set WER
\werOursBestFive{} with five takes).

\begin{table}[t]
  \centering
  \caption{Benchmark of the two models of \cref{tab:abl-pretrain}
  (5\,000 steps each, BPE text without phonemes, no manner level, house
  voice). WER by Whisper large-v3; one take at $T{=}0.8$ / best of 5.
  Fillers: inserted per 100 words, one take, pause limit 0.56\,s; real
  held-out recordings insert 0.48. UTMOS with the pause limit.}
  \label{tab:abl-pretrain-bench}
  \small
  \renewcommand{\arraystretch}{1.15}
  \begin{tabular}{@{}lcc@{}}
    \toprule
    & \sffamily A: pretrained & \sffamily B: from scratch \\
    \midrule
    Comparison WER, 1 / 5 & 0.154 / 0.068 & \best{0.084} / \best{0.050} \\
    Names hard recall, 1 / 5 & 0.36 / \best{0.62} & \best{0.39} / 0.53 \\
    Held-out WER, 1 / 5 & 0.269 / \best{0.083} & \best{0.250} / 0.131 \\
    Fillers, comparison / held-out & 0.66 / 0.91 & 0.53 / 1.11 \\
    Pause p90 without limit (s), comp.\ / held-out & 1.49 / 1.15 & 1.37 / 1.65 \\
    UTMOS, comparison / held-out & \best{3.76} / \best{3.21} & 2.84 / 2.46 \\
    Frame-limit hits, comparison, 1 take & 5 / 30 & \best{0 / 30} \\
    \bottomrule
  \end{tabular}
\end{table}

\subsection{Reading-stage ablations}
\begin{figure}[t]
  \centering
  \sffamily
  \begin{tikzpicture}
\begin{axis}[
  kzplot,
  xbar, bar width=5pt,
  width=0.80\linewidth, height=6.2cm,
  xmin=0.4, xmax=0.92,
  xtick={0.4,0.5,0.6,0.7,0.8,0.9},
  xticklabel style={/pgf/number format/fixed, /pgf/number format/precision=1,
    /pgf/number format/fixed zerofill},
  xmajorgrids,
  xlabel={Hard recall, names set},
  ytick=data,
  y dir=reverse,
  enlarge y limits=0.12,
  symbolic y coords={bpe,phon,lively,mask,norm,livnorm},
  yticklabels={BPE text (main run), + phonemes, {\hspace*{1.2em}lively$^\dagger$},
    {\hspace*{1.2em}BPE masking 0.3$^\dagger$}, + normalisation, {\hspace*{1.2em}lively + norm.$^\dagger$}},
  yticklabel style={align=left, text width=3.3cm},
  yticklabel style={/pgf/number format/assume math mode=false},
  nodes near coords,
  nodes near coords align={horizontal},
  every node near coord/.append style={/pgf/number format/fixed,
    /pgf/number format/precision=2, /pgf/number format/fixed zerofill},
  legend style={at={(0.5,1.02)}, anchor=south}, legend columns=2, reverse legend,
  legend style={/tikz/every even column/.append style={column sep=8pt}},
]
\addplot[fill=kzaccent, draw=none] coordinates
  {(0.66,bpe) (0.65,phon) (0.64,lively) (0.64,mask) (0.86,norm) (0.81,livnorm)};
\addlegendentry{best of 3}
\addplot[fill=kzbase, draw=none] coordinates
  {(0.63,bpe) (0.54,phon) (0.64,lively) (0.57,mask) (0.81,norm) (0.68,livnorm)};
\addlegendentry{single take}
\end{axis}
\end{tikzpicture}
  \caption{Hard recall on the names set for the reading-stage variants of
  \cref{tab:ablation}, single take at $T{=}0.8$ and best of 3. Side
  branches are marked $\dagger$.}
  \label{fig:ablation}
\end{figure}
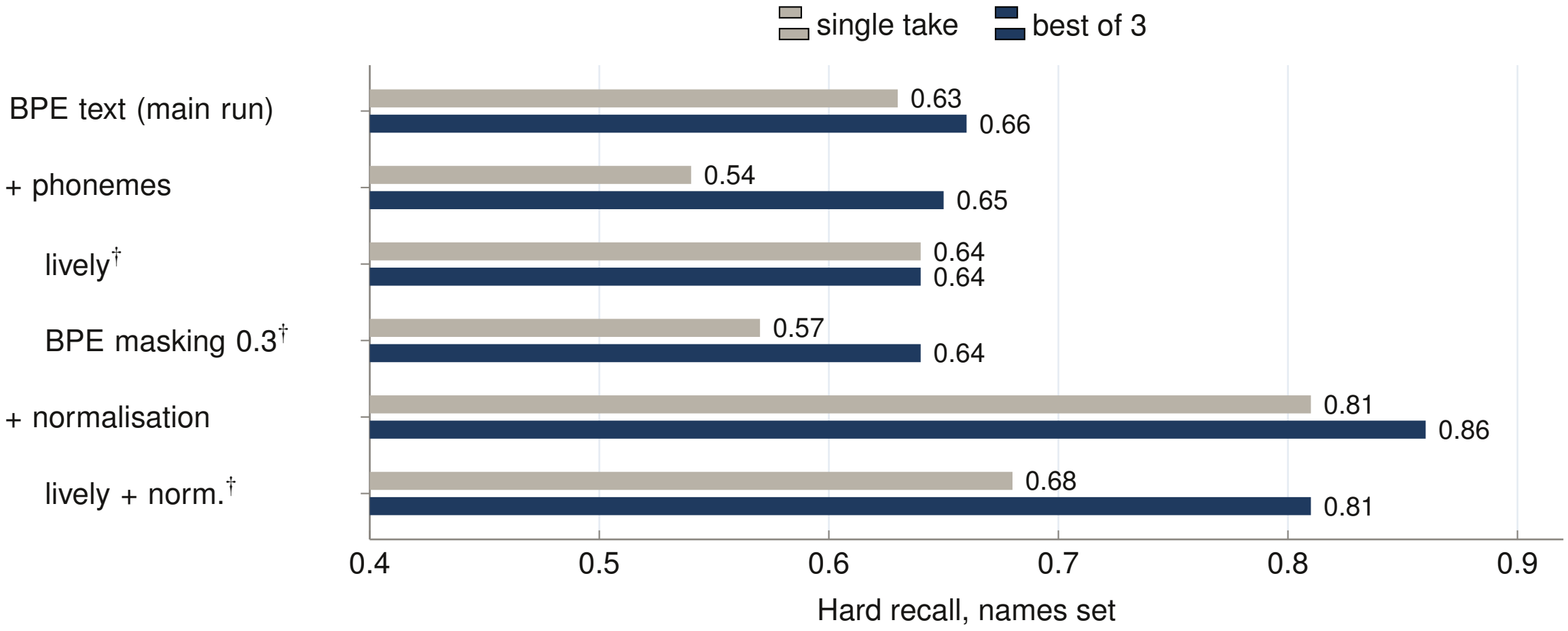

\Cref{tab:ablation} compares the continuations of the main run. The
largest gain on hard words comes from text normalisation: the sources
differ in casing, and numbers appear both as digits and as words, so the
model learned several spellings for the same sound. Unifying casing and
writing numbers out raised hard recall from 0.54--0.64 to 0.81 with a
single take. Phonemes alone did not raise hard recall, but the model does
read them: with phonemes zeroed at inference, recall of the normalised
model drops from 0.81 to 0.74. Masking BPE ids of word tokens during
training, to force reading from phonemes, did not help. Fine-tuning on
lively speech brings tempo and pitch range closer to real speech.
\Cref{fig:ablation} shows the hard-recall results of
\cref{tab:ablation} as bars.

\begin{table}[t]
  \centering
  \caption{Reading-stage variants. Names set: hard recall (single take at
  $T{=}0.8$ and best of 3) and WER (best of 3). Held-out set: WER (single
  take and best of 3; real recordings 0.103), and tempo and F0 range
  relative to the real recordings (1.00 = equal). Each variant continues
  the one above it in \cref{tab:recipe}, except the side branches marked
  $\dagger$. $\ddagger$: the released model (\cref{tab:recipe}) on the
  later bench of the release, with best of 5 in place of best of 3, pause
  limit 0.56\,s and no manner level; tempo and F0 with one take. It is not
  directly comparable with the rows above.}
  \label{tab:ablation}
  \small
  \renewcommand{\arraystretch}{1.15}
  \setlength{\tabcolsep}{4pt}
  \begin{tabular}{@{}lccccccc@{}}
    \toprule
    & \multicolumn{3}{c}{\sffamily Names set} & \multicolumn{2}{c}{\sffamily Held-out WER}
    & \multicolumn{2}{c}{\sffamily vs.\ real} \\
    \cmidrule(lr){2-4}\cmidrule(lr){5-6}\cmidrule(lr){7-8}
    \sffamily Variant & \sffamily rec.\ 1 & \sffamily rec.\ b3 & \sffamily WER b3
      & \sffamily 1 take & \sffamily b3 & \sffamily tempo & \sffamily F0 \\
    \midrule
    BPE text (main run) & 0.63 & 0.66 & 0.093 & 0.145 & 0.071 & 1.15 & 0.87 \\
    + phonemes & 0.54 & 0.65 & 0.106 & 0.137 & 0.093 & 1.12 & 0.83 \\
    \quad lively$^\dagger$ & 0.64 & 0.64 & 0.112 & 0.124 & 0.065 & \best{1.05} & \best{0.95} \\
    \quad BPE masking 0.3$^\dagger$ & 0.57 & 0.64 & 0.106 & --- & 0.084 & 1.12 & 0.92 \\
    + normalisation & \best{0.81} & \best{0.86} & \best{0.055} & \best{0.120} & 0.064 & 1.15 & 0.93 \\
    \quad lively + norm.$^\dagger$ & 0.68 & 0.81 & 0.085 & 0.121 & 0.051 & 1.14 & 0.81 \\
    \midrule
    Released model$^\ddagger$ & 0.78 & 0.86 & 0.053 & 0.111 & 0.041 & 1.04 & 0.98 \\
    \bottomrule
  \end{tabular}
\end{table}

The masked-BPE variant once produced a long hallucination with a single
take, which made its single-take held-out WER meaningless (0.90); we omit
it.

\subsection{Comparison with commercial systems}
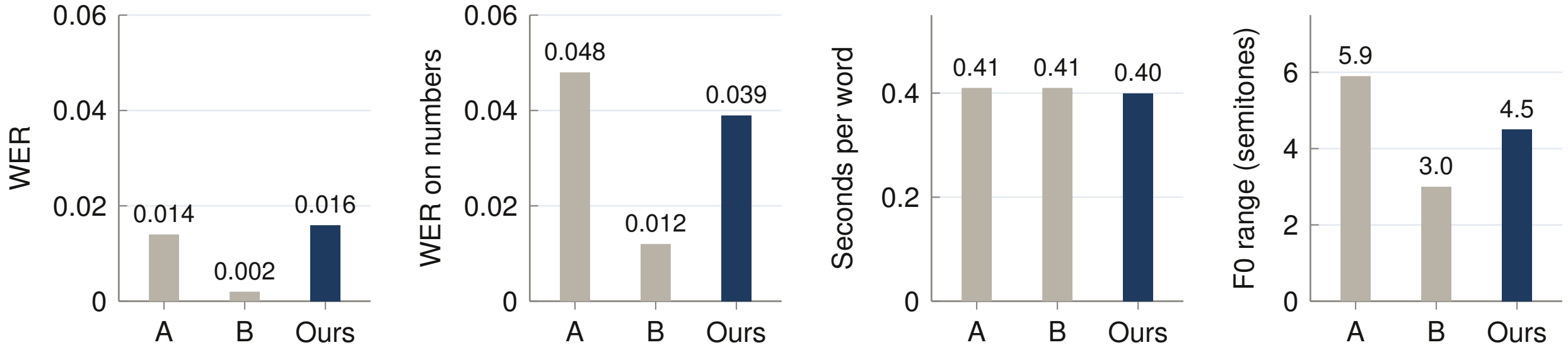
\begin{figure}[t]
  \centering
  \sffamily
  \newcommand{\kzcmp}[5]{%
\begin{tikzpicture}
\begin{axis}[
  kzplot,
  ybar, bar width=9pt, bar shift=0pt,
  scale only axis, width=0.16\linewidth, height=3.0cm,
  ymin=0, ymax=#2,
  enlarge x limits=0.28,
  symbolic x coords={A,B,C},
  xtick={A,B,C}, xticklabels={A, B, Ours},
  xticklabel style={/pgf/number format/assume math mode=false},
  yticklabel style={/pgf/number format/fixed},
  ylabel={#1},
  ymajorgrids,
  nodes near coords,
  point meta=explicit symbolic,
]
\addplot[fill=kzbase, draw=none] coordinates {(A,#3)[#3] (B,#4)[#4]};
\addplot[fill=kzaccent, draw=none] coordinates {(C,#5)[#5]};
\end{axis}
\end{tikzpicture}}
\kzcmp{WER}{0.06}{\werEleven}{\werOpenAI}{\werOursBestFive}\hfill
\kzcmp{WER on numbers}{0.06}{\werNumEleven}{\werNumOpenAI}{\werNumOurs}\hfill
\kzcmp{Seconds per word}{0.55}{\spwEleven}{\spwOpenAI}{\spwOurs}\hfill
\kzcmp{F0 range (semitones)}{7.5}{\fzEleven}{\fzOpenAI}{\fzOurs}
  \caption{Comparison set (30 texts), values of \cref{tab:compare}. A and
  B: commercial systems, one take per text. Ours: \caesura{} without a
  manner level, best of 5 takes chosen by a different recogniser (Whisper large-v3-turbo) than the
  one used for scoring (Whisper large-v3). WER: lower is better; tempo
  and pitch range have no better direction.}
  \label{fig:compare}
\end{figure}

\Cref{tab:compare} compares \caesura{} with two commercial text-to-speech
services on the comparison set: A is ElevenLabs \texttt{eleven\_v4} with a
stock male voice, B is OpenAI \texttt{gpt-4o-mini-tts} with the voice
\emph{onyx}. Both were called through their public APIs with default
settings on 26 November 2026, one take per text. All audio, ours included,
was only normalised in loudness ($-23$\,LUFS) and stored as 24\,kHz WAV.
We give our results both without a manner level, as reading
is benchmarked elsewhere in the paper, and at the released default
(level~1, $g{=}3$). Our best-of-5 result selects among five takes
with Whisper large-v3-turbo and is scored with Whisper large-v3, so the
table also gives our single-take WER. With five takes, \caesura{} reads the
comparison set about as accurately as the first commercial system, and
better on numbers; both commercial systems read every name correctly,
\caesura{} does not (the names category has only 17 words, so these values
are noisy). Without a level, tempo is the same for all three and pitch
range lies between the two. At the default level the model speaks about
10\,\% slower, because it adds fillers and pauses. Its single-take WER
rises to \werOursDef{} (0.043 on another set of takes with the same
settings), mostly from single bad takes on numbers and in the monologue;
with five takes it is \werOursDefFive{}.
\Cref{fig:compare} plots these measures side by side.

\begin{table}[t]
  \centering
  \caption{Comparison set (30 texts), WER by Whisper large-v3. Commercial
  systems: one take per text. \caesura{}: released model with the pause
  limit, one take at $T{=}0.8$ and best of 5 chosen by a different
  recogniser, without a manner level and at the released default
  (level~1, $g{=}3$). Names: the texts with rare names.}
  \label{tab:compare}
  \small
  \renewcommand{\arraystretch}{1.15}
  \begin{tabular}{@{}lccccc@{}}
    \toprule
    \sffamily System & \sffamily WER & \sffamily Numbers & \sffamily Names
      & \sffamily s/word & \sffamily F0 range (st) \\
    \midrule
    Commercial A (ElevenLabs) & \werEleven{} & \werNumEleven{} & 0 & \spwEleven{} & \fzEleven{} \\
    Commercial B (OpenAI) & \best{\werOpenAI{}} & \best{\werNumOpenAI{}} & 0 & \spwOpenAI{} & \fzOpenAI{} \\
    \midrule
    \caesura{}, 1 take & \werOursOne{} & \werNumOursOne{} & \werNameOursOne{} & \spwOursOne{} & \fzOursOne{} \\
    \kzrow \caesura{}, best of 5 & \werOursBestFive{} & \werNumOurs{} & \werNameOurs{} & \spwOurs{} & \fzOurs{} \\
    \midrule
    \caesura{}, level 1, $g{=}3$, 1 take & \werOursDef{} & \werNumOursDef{} & \werNameOursDef{} & \spwOursDef{} & \fzOursDef{} \\
    \kzrow \caesura{}, level 1, $g{=}3$, best of 5 & \werOursDefFive{} & \werNumOursDefFive{} & \werNameOursDefFive{} & \spwOursDefFive{} & \fzOursDefFive{} \\
    \bottomrule
  \end{tabular}
\end{table}

On the held-out set, without a level, the best of five takes reaches a
WER of \werValOurs{} (0.111 with one take) with a pitch range of
\fzValOurs{} of the real one; at the default level it reaches 0.027
(0.097 with one take), but speaks 1.26 times slower than the real
speakers. The
real recordings score 0.103 against their transcripts; this is a floor of
agreement between the recogniser and spontaneous transcripts, not a
better-than-human result for the synthetic speech.

\subsection{What the model listens to}
The difference in validation loss with and without an input shows how much
the model uses it (\cref{tab:gains}). Removing the voice prompt raises the
codebook-0 cross-entropy by \prmGain{} nats; removing the context turn by
only \ctxGain{}, as after the main run (\ctxGainBase{}). Both are measured
on validation items that have a context turn. The voice prompt
clearly steers the output; the other speaker's turn hardly does. A likely
reason is the data: only about a quarter of the context turns are real
previous turns of the same conversation (135\,k of \nSIIctx{}); the rest are
clips of another speaker matched in manner, which say little about how the
target continues. In practice, then, \caesura{} with a context turn speaks
as it would without one: taking the manner of the reply from the other
speaker did not work in this version, and we report it as a negative
result (Section~\ref{sec:negative}).

\begin{table}[t]
  \centering
  \caption{Increase in validation codebook-0 cross-entropy when an input
  is removed (higher = used more).}
  \label{tab:gains}
  \small
  \renewcommand{\arraystretch}{1.15}
  \begin{tabular}{@{}lcc@{}}
    \toprule
    \sffamily Model & \sffamily Voice prompt & \sffamily Context turn \\
    \midrule
    Main run (BPE), step 34\,000 & 0.045 & \ctxGainBase{} \\
    \kzrow Released model & \prmGain{} & \ctxGain{} \\
    \bottomrule
  \end{tabular}
\end{table}

\subsection{How the model speaks}
Beyond reading accuracy, we measure how the speech is timed
(\cref{tab:manner}): pauses inside speech, fillers that are not in the
text, the variation of tempo across a text and the pitch range. Fillers
are counted from a verbatim transcription by Whisper prompted to keep
them, minus those already in the input text. The model is shown without a
manner level and at the default (level~1, $g{=}3$,
Section~\ref{sec:levels}), with the pause limit of 0.56\,s described
below.

\begin{table}[t]
  \centering
  \caption{Timing and manner of the released model, pause limit 0.56\,s,
  one take per text unless marked best of 5 (comparison set only). Comparison set: house voice. Held-out set: each
  speaker's own prompt, against the real recordings passed through the
  codec. Fillers and pauses per 100 words; pause length at the median and
  90th percentile; pause share of the total duration; tempo CV is the
  coefficient of variation of tempo within a text.}
  \label{tab:manner}
  \small
  \renewcommand{\arraystretch}{1.15}
  \setlength{\tabcolsep}{4pt}
  \begin{tabular}{@{}llcccccc@{}}
    \toprule
    \sffamily Set & \sffamily System & \sffamily Fillers & \sffamily Pauses
      & \sffamily Pause p50/p90 (s) & \sffamily Pause share & \sffamily Tempo CV
      & \sffamily F0 (st) \\
    \midrule
    Comparison & \caesura{}, no level & 0.67 & 9.7 & 0.49 / 0.65 & 0.104 & 0.133 & 4.69 \\
    \kzrow & \caesura{}, level 1, $g{=}3$ & 2.44 & 10.7 & 0.45 / 0.66 & 0.114 & 0.158 & 4.44 \\
     & \quad no level, best of 5 & 0.54 & 9.9 & 0.41 / 0.64 & 0.102 & 0.132 & 4.71 \\
     & \quad level 1, $g{=}3$, best of 5 & 1.90 & 10.3 & 0.40 / 0.63 & 0.102 & 0.149 & 4.27 \\
     & Commercial A & 0 & 9.5 & 0.37 / 0.56 & 0.084 & 0.105 & 5.89 \\
     & Commercial B & 0 & 11.3 & 0.42 / 0.70 & 0.121 & 0.133 & 2.97 \\
    \midrule
    Held-out & \caesura{}, no level & 0.78 & 10.1 & 0.48 / 0.73 & 0.136 & 0.115 & 4.54 \\
     & \caesura{}, level 1, $g{=}3$ & 3.92 & 9.4 & 0.54 / 0.79 & 0.130 & 0.132 & 4.51 \\
     & Real recordings & 0.48 & 8.0 & 0.37 / 0.67 & 0.100 & 0.157 & 5.02 \\
    \bottomrule
  \end{tabular}
\end{table}

Three things stand out. First, the model adds fillers on its own even
without a level: \fillScriptOurs{} per 100 words on written scripts and
\fillValOurs{} on held-out items, where the real speakers insert
\fillValReal{}. At the default level this rises to \fillDefExt{} in the
house voice; on held-out voices the same setting gives \fillDefVal{}, far
more than real speech (Section~\ref{sec:levels}). Second, with the pause
limit, pause length matches real speech and the commercial systems
(90th percentile 0.65--0.79\,s against 0.56--0.70\,s), but pauses are
somewhat more frequent and take a larger share of the time. Third, tempo
varies within a text more than in either commercial system on the
comparison set (CV 0.133--0.158 against 0.105 and 0.133), and less than
in real speech on the held-out set (0.115--0.132 against 0.157).
Choosing the best of five takes by WER lowers the inserted fillers at the
default level from 2.44 to 1.90 per 100 words, because the recogniser
counts a filler as an inserted word: selection by accuracy works against
natural manner. On an earlier checkpoint without levels (\cref{tab:recipe},
lively speech) it removed them entirely. The released model therefore
uses a single take.

\paragraph{Limiting pauses at inference.}
Without a limit, the 90th percentile of pauses inside speech was
\pauseNinetyOld{}\,s on the lively-speech checkpoint, against at most
\pauseNinetyRef{}\,s for real speech and both commercial systems, and the
longest pauses reached \pauseMaxOld{}\,s. These pauses come from runs of
codec frames that decode to silence. We
mark a codebook-0 code as silent if at least 90\% of its occurrences in
10-second stretches of training audio are 30\,dB below the stretch's
95th-percentile level; \silCodes{} codes qualify, covering \silCover{}\% of
silent frames and \silSpeech{}\% of speech frames. During sampling, once
a run of silent frames reaches a limit, these codes are masked until a
non-silent frame is produced. \Cref{tab:pauses} compares no limit with
limits of 0.8\,s and 0.56\,s on the same seeds. At 0.56\,s the pauses are
as short as in real speech and in both commercial systems, while WER and
UTMOS stay within the noise of these small sets; the number of fillers
does not change either. The released model uses this limit by default.

\begin{table}[t]
  \centering
  \caption{Pause limit at inference, lively-speech checkpoint
  (\cref{tab:recipe}), one take per text, same seeds.
  Comparison set / held-out set where two values are given. UTMOS of the
  held-out real recordings is low because they are narrow-band and pass
  through the codec.}
  \label{tab:pauses}
  \small
  \renewcommand{\arraystretch}{1.15}
  \setlength{\tabcolsep}{4pt}
  \begin{tabular}{@{}lcccc@{}}
    \toprule
    \sffamily System & \sffamily Pause p90 (s) & \sffamily Pause share
      & \sffamily WER & \sffamily UTMOS \\
    \midrule
    \caesura{}, no limit & 1.26 / 1.71 & 0.135 / 0.186 & 0.046 / 0.128 & 3.95 / 3.23 \\
    \caesura{}, limit 0.8\,s & 0.82 / 1.08 & 0.107 / 0.160 & 0.050 / 0.105 & 3.96 / 3.22 \\
    \kzrow \caesura{}, limit 0.56\,s & 0.62 / 0.74 & 0.115 / 0.143 & 0.053 / 0.128 & 3.93 / 3.26 \\
    \midrule
    Commercial A & 0.56 & 0.084 & 0.006 & \utmosEleven{} \\
    Commercial B & 0.70 & 0.121 & \best{0.002} & \best{\utmosOpenAI{}} \\
    Real recordings (held-out) & 0.67 & 0.100 & 0.108 & \utmosValReal{} \\
    \bottomrule
  \end{tabular}
\end{table}

For the released model at its default setting, UTMOS places \caesura{}
(\utmosOurs{}; \utmosOursRange{} over all levels and $g$) below both
commercial systems (\utmosEleven{} and \utmosOpenAI{}) on the comparison
set. On the held-out set it is above the real recordings
(\utmosValOurs{} against \utmosValReal{}), which says more about the
narrow-band, codec-passed references than about the model.

\subsection{Controlling liveliness}
\label{sec:levels}
\Cref{tab:levels} shows how the manner level and its guidance change the
speech of the released model, on the comparison set in the house voice and
on the held-out set in each speaker's own voice. With the house voice the
level alone does little: the voice prompt is a calm podcast clip, and it
outweighs the level (at $g{=}1$, level~2 adds fewer fillers than
level~1). Guidance restores the order. At $g{=}3$ the model inserts 0.14,
2.44 and 3.25 fillers per 100 words at levels 0, 1 and 2, and at level~1
the WER (0.043) is no worse than with the calm level. Level~0 stays calm
at every $g$. On held-out voices the level steers more easily and
guidance overshoots: at $g{=}3$ level~2 inserts 8.0 fillers per 100 words,
against 0.48 in the real recordings. UTMOS on the house voice stays
between 3.74 and 3.89 in every cell. The released setting is the house
voice at level~1 with $g{=}3$.

\begin{table}[t]
  \centering
  \caption{Manner level $\times$ level guidance $g$, released model, pause
  limit 0.56\,s, one take per text, same seeds. Inserted fillers per 100
  words / WER. Comparison set: house voice. Held-out set: each speaker's own
  prompt; real recordings insert 0.48. Level~0 on the held-out set was not
  run in this bench. Marked: the released setting.}
  \label{tab:levels}
  \small
  \renewcommand{\arraystretch}{1.15}
  \begin{tabular}{@{}llccc@{}}
    \toprule
    \sffamily Set & \sffamily Level & $g{=}1$ & $g{=}2$ & $g{=}3$ \\
    \midrule
    Comparison & 0 & 0.54 / 0.052 & 0.13 / 0.043 & 0.14 / 0.053 \\
     & 1 & 0.54 / 0.063 & 0.94 / 0.070 & \best{2.44 / 0.043} \\
     & 2 & 0.97 / 0.055 & 1.75 / 0.083 & 3.25 / 0.066 \\
    \midrule
    Held-out & 1 & 1.74 / 0.075 & 4.01 / 0.081 & 3.92 / 0.088 \\
     & 2 & 1.58 / 0.102 & 6.07 / 0.102 & 8.03 / 0.116 \\
    \bottomrule
  \end{tabular}
\end{table}

A slower learning rate for the new parameters ($5\cdot10^{-5}$ instead of
$2\cdot10^{-4}$) gives the same validation loss but a weaker level: at
$g{=}3$, 0.14, 1.33 and 2.15 fillers per 100 words, with level~1 at a WER
of 0.091. Repeating level-1 and level-2 clips four times in training makes
the level work without guidance (1.2--1.3 fillers at $g{=}1$) but raises
WER to 0.05--0.07 in the lively cells. Guiding on the voice prompt at the
same time cancels the level: the prompt term pulls the manner back to the
calm prompt (0.4 fillers at level~2) and costs WER and UTMOS.

\subsection{Speed}
We measured the released model at its default setting (level~1,
$g{=}3$) on one RTX PRO 6000 Blackwell GPU with a
key/value cache over ten texts of the comparison set. The first 240\,ms
of audio, including codec decoding, are ready after \ttfaMed{}\,ms at the
median (\ttfaPninety{}\,ms at the 90th percentile); text tokenisation and
building the prefix are not included. One generation step of an 80\,ms
frame takes \msFrame{}\,ms, about three times faster than real time for a
single stream. Whole texts, read in chained chunks with decoding, run at
a real-time factor of \rtfOne{} with one take and \rtfFive{} with the best
of five takes generated in one batch, including the recogniser that picks
the best take. Generating the five takes in one batch is \batchGain{}
times faster than generating them one after another. Level guidance runs
every take with and without the level in one batch, doubling the batch,
but costs only about 4\,\% per step (\msFrameNoG{}\,ms without it), since
the GPU runs the doubled batch in parallel.

\section{What did not work}
\label{sec:negative}

\paragraph{The v0.1 line.}
The first version of \caesura{} took a different route
(\cref{tab:v01}). A model that plans speech codes from a script, trained
from scratch on about 350 hours of transcribed conversation, could not read
(WER 0.47 against 0.13 for the real speech through the codec). Text-free
pretraining of a 306\,M model on about 19 thousand hours of conversation,
followed by the same script conditioning, gave good sound and natural
fillers but almost ignored the text (WER 0.66). What worked was to start
from the best checkpoint of our full-duplex dialogue model (483\,M, Mimi,
8 codebooks) and add a phoneme encoder, gated cross-attention into the
script in every second temporal layer and a word cursor that predicts, at
each frame, how many new words begin. After 7\,000 steps on about 460 hours
of read speech it read with a WER of 0.079 (real speech through the codec:
0.023). With about 3\,800 hours of spontaneous speech, a per-clip manner
level measured from verbatim transcripts, and fixes to sampling, text
normalisation and take selection, v0.1 reached a WER of 0.045 on its own
benchmark (real speech 0.060).

The cursor design had two costs: every training clip needed a word-level
alignment, and the base model was built for dialogue, not reading. The
present design drops both. Note that the comparison is not controlled: the
v2 model is pretrained on five times more audio and fine-tuned on about
1.7 times as much transcribed speech, so we cannot attribute its success to the
prefix formulation alone.

\begin{table}[t]
  \centering
  \caption{The v0.1 line, in order. WER by Whisper; ``ceiling'' is real
  speech passed through the codec on the same set.}
  \label{tab:v01}
  \small
  \renewcommand{\arraystretch}{1.15}
  \begin{tabular}{@{}>{\raggedright\arraybackslash}p{0.46\linewidth}
                   >{\raggedright\arraybackslash}p{0.24\linewidth}l@{}}
    \toprule
    \sffamily Route & \sffamily WER (ceiling) & \sffamily Verdict \\
    \midrule
    Own acoustic decoder on low-bitrate codes & --- & dropped: Mimi kept \\
    Plan model from scratch, $\sim$350\,h transcribed & 0.47 (0.13) & refuted \\
    Text-free pretraining, $\sim$19\,k\,h, then script & 0.66 & refuted \\
    Dialogue model + cross-attention + word cursor & 0.079 (0.023) & confirmed \\
    \kzrow v0.1 release: + 3.8\,k\,h spontaneous, manner level, fixes & 0.045 (0.060) & v0.1 \\
    \bottomrule
  \end{tabular}
\end{table}

\paragraph{Phoneme cursor.}
In v0.1, moving the cursor per phoneme instead of per word made hard words
worse (55\% against 62\% recognised).

\paragraph{Own acoustic decoder.}
A decoder on a lower-bitrate code of our own kept laughter better than a
voice-conversion baseline, but lost fillers and laughter in the codes
themselves (42\% of laughs and 74\% of fillers kept, against 80\% and 91\%
for copy-synthesis from the same codes). Mimi was at least as good on every
measure, and we kept it.

\paragraph{Manner is tied to voice.}
With a simple read/spontaneous flag, voices that came from read speech
stayed almost flat even when asked to be lively (0.2 fillers per 100 words
against about 1.9 for conversational voices). A manner level measured per
clip did better than a per-source flag, but did not remove the effect.

\paragraph{Manner from the other speaker's turn.}
One goal of v2 was a reply whose manner follows the turn it answers: calm
after a calm question, lively after an excited one. This did not work. The
turn of the other speaker barely changes the prediction (\cref{tab:gains}),
and later checkpoints confirm it (0.002 nats for the context turn against
0.044 for the voice prompt on the same validation items). Our context
turns are mostly not real previous turns, so they carry little information
about the target's manner; an earlier run on conversational pairs, where
every context turn is real, was closed when the single-speaker recipe
replaced it, before it gave a result that would change this conclusion.
We keep the input in the model but make no claim about it. Making it work
needs data first: real dialogues in which the reply carries over the
manner of the previous turn, evaluated by giving the same reply text after
a calm and after a lively turn. This is our next step.

\section{Limitations}
\label{sec:limitations}

\paragraph{Evaluation.}
All results are automatic and from one training seed. We have not run
listening tests; WER, tempo and pitch range show that the model reads and
how it speaks, not that people prefer it. The comparison set has 30 texts,
and the commercial systems were sampled once per text while our best
result selects among five takes, and that selection also removes the
fillers the model adds on its own (\cref{tab:manner}). Reading accuracy
is benchmarked without a manner level except in \cref{tab:compare}, and
the pause-limit comparison comes from the checkpoint before the manner
levels (\cref{tab:recipe}). Manner with best of five takes was measured on
the comparison set only. UTMOS is a predictor, not a listening test.

\paragraph{Pauses.}
Without a limit, pauses inside speech are too long (\cref{tab:pauses}).
The limit of \cref{tab:pauses} fixes their length with a rule at
inference; the model itself has not learned it, and the rule could cut a
pause that a text calls for.

\paragraph{Narrow-band data.}
All reading-stage audio and most of the pretraining audio has no content
above 8\,kHz, so the model rarely produces the upper half of the codec's
band.

\paragraph{Names and rare words.}
\caesura{} still misreads rare names that both commercial systems read
correctly (\cref{tab:compare}). Phonemes are read by the model but do not
yet fix this.

\paragraph{Failures.}
Sampling occasionally loops. At the default setting, 2 of 30 single takes
on the comparison set and 1 of 40 on the held-out set ran to the frame
limit; with best of five, 1 of 30 on the comparison set still did. None
did on the names set. Without a level, 1 of 30 single takes did, and in
the manner bench one piece had to be restarted without continuing from
the previous one (level~2, $g{=}1$). Taking the best of several takes hides this,
but the model itself needs protection against repetition at inference.
We did not measure loops shorter than the frame limit.

\paragraph{Liveliness in other voices.}
Level guidance is tuned for the house voice. With voices of the held-out
set, the same setting adds several times more fillers than real speakers
do (\cref{tab:levels}).

\paragraph{Scope.}
English only, one speaker per generation. The other speaker's turn, which
was meant to steer manner, is barely used (\cref{tab:gains},
Section~\ref{sec:negative}). Laughter and other non-speech sounds are not
controlled.

\paragraph{Voice cloning.}
The voice prompt sets the voice, and the released model speaks in one
house voice. We do not claim voice cloning: in our tests, voices taken
from short or phone-quality recordings were not good enough by ear, so
cloning is left to future work.

\paragraph{Data.}
We describe the data by type and amount only. The pretraining audio comes
from publicly available recordings whose individual terms we did not
review one by one; we do not redistribute any audio.

\paragraph{Ethics.}
The voice prompt accepts any recording, so the model could be pointed at
a real person's voice, even if poorly. Use voices only with the speaker's consent and
disclose that the speech is synthetic. The released model does not
watermark its output, and we provide no detector; adding one is future
work.

\section{Conclusion}
\label{sec:conclusion}

\caesura{} is built in two steps: a speech language model learns how people
talk from about \hPTencodedM{} hours of conversation with no text, and then
learns to read from \hSII{} hours of transcribed speech, with the script and
a voice prompt placed before the target in one sequence. With zero-initialised
additions, the reading stage starts exactly from the pretrained model,
and with the same budget it ends ahead of a model trained from scratch in
loss and in predicted naturalness, though not in the accuracy of single
takes. Text normalisation, not new inputs, fixed most errors on hard
words, and speech that the model learned from conversation keeps a tempo
close to real speech. Names, repetition loops and a reply that takes its
manner from the other speaker remain open; the last is our next step.

\paragraph{Availability.}
\begin{itemize}
  \item Inference code (Apache-2.0), tag \texttt{v0.1.0}:
    \url{https://github.com/Manifestro/caesura}; the same version is on
    PyPI as \texttt{caesura-tts} 0.1.0
  \item Text-to-speech model, \nParamsSII{} parameters, with the house
    voice (Apache-2.0), revision \texttt{09f381c}:
    \url{https://huggingface.co/manifestro/caesura-0.6B}
  \item Conversational pretrained model, \nParamsPT{} parameters, no text
    input (Apache-2.0): \url{https://huggingface.co/manifestro/caesura-0.5B-pretrain}
  \item Listening examples: \url{https://manifestro.io/models/caesura}
\end{itemize}

\bibliographystyle{plainnat}
{\small\bibliography{refs}}

\begin{thebibliography}{20}
\providecommand{\natexlab}[1]{#1}
\providecommand{\url}[1]{\texttt{#1}}
\expandafter\ifx\csname urlstyle\endcsname\relax
  \providecommand{\doi}[1]{doi: #1}\else
  \providecommand{\doi}{doi: \begingroup \urlstyle{rm}\Url}\fi

\bibitem[Ainslie et~al.(2023)Ainslie, Lee-Thorp, de~Jong, Zemlyanskiy,
  Lebr{\'o}n, and Sanghai]{ainslie2023gqa}
Joshua Ainslie, James Lee-Thorp, Michiel de~Jong, Yury Zemlyanskiy, Federico
  Lebr{\'o}n, and Sumit Sanghai.
\newblock {GQA}: Training generalized multi-query transformer models from
  multi-head checkpoints.
\newblock In \emph{Proc. EMNLP}, 2023.
\newblock arXiv:2305.13245.

\bibitem[{Carnegie Mellon University}()]{cmudict}
{Carnegie Mellon University}.
\newblock The {CMU} pronouncing dictionary.
\newblock \url{http://www.speech.cs.cmu.edu/cgi-bin/cmudict}.

\bibitem[Chen et~al.(2022)Chen, Wang, Chen, Wu, Liu, Chen, Li, Kanda, Yoshioka,
  Xiao, Wu, Zhou, Ren, Qian, Qian, Wu, Zeng, Yu, and Wei]{chen2022wavlm}
Sanyuan Chen, Chengyi Wang, Zhengyang Chen, Yu~Wu, Shujie Liu, Zhuo Chen, Jinyu
  Li, Naoyuki Kanda, Takuya Yoshioka, Xiong Xiao, Jian Wu, Long Zhou, Shuo Ren,
  Yanmin Qian, Yao Qian, Jian Wu, Michael Zeng, Xiangzhan Yu, and Furu Wei.
\newblock {WavLM}: Large-scale self-supervised pre-training for full stack
  speech processing.
\newblock \emph{IEEE Journal of Selected Topics in Signal Processing},
  16\penalty0 (6):\penalty0 1505--1518, 2022.

\bibitem[Chen et~al.(2024)Chen, Niu, Ma, Deng, Wang, Zhao, Yu, and
  Chen]{chen2024f5tts}
Yushen Chen, Zhikang Niu, Ziyang Ma, Keqi Deng, Chunhui Wang, Jian Zhao, Kai
  Yu, and Xie Chen.
\newblock {F5-TTS}: A fairytaler that fakes fluent and faithful speech with
  flow matching, 2024.
\newblock arXiv:2410.06885.

\bibitem[D{\'e}fossez et~al.(2024)D{\'e}fossez, Mazar{\'e}, Orsini, Royer,
  P{\'e}rez, J{\'e}gou, Grave, and Zeghidour]{defossez2024moshi}
Alexandre D{\'e}fossez, Laurent Mazar{\'e}, Manu Orsini, Am{\'e}lie Royer,
  Patrick P{\'e}rez, Herv{\'e} J{\'e}gou, Edouard Grave, and Neil Zeghidour.
\newblock Moshi: a speech-text foundation model for real-time dialogue, 2024.
\newblock arXiv:2410.00037.

\bibitem[Dehghani et~al.(2019)Dehghani, Gouws, Vinyals, Uszkoreit, and
  Kaiser]{dehghani2019universal}
Mostafa Dehghani, Stephan Gouws, Oriol Vinyals, Jakob Uszkoreit, and {\L}ukasz
  Kaiser.
\newblock Universal transformers.
\newblock In \emph{Proc. ICLR}, 2019.
\newblock arXiv:1807.03819.

\bibitem[Du et~al.(2024{\natexlab{a}})Du, Chen, Zhang, Hu, Lu, Yang, Hu, Zheng,
  Gu, Ma, Gao, and Yan]{du2024cosyvoice}
Zhihao Du, Qian Chen, Shiliang Zhang, Kai Hu, Heng Lu, Yexin Yang, Hangrui Hu,
  Siqi Zheng, Yue Gu, Ziyang Ma, Zhifu Gao, and Zhijie Yan.
\newblock {CosyVoice}: A scalable multilingual zero-shot text-to-speech
  synthesizer based on supervised semantic tokens, 2024{\natexlab{a}}.
\newblock arXiv:2407.05407.

\bibitem[Du et~al.(2024{\natexlab{b}})Du, Wang, Chen, Shi, Lv, Zhao, Gao, Yang,
  Gao, Wang, Yu, Liu, Sheng, Gu, Deng, Wang, Zhang, Yan, and
  Zhou]{du2024cosyvoice2}
Zhihao Du, Yuxuan Wang, Qian Chen, Xian Shi, Xiang Lv, Tianyu Zhao, Zhifu Gao,
  Yexin Yang, Changfeng Gao, Hui Wang, Fan Yu, Huadai Liu, Zhengyan Sheng, Yue
  Gu, Chong Deng, Wen Wang, Shiliang Zhang, Zhijie Yan, and Jingren Zhou.
\newblock {CosyVoice} 2: Scalable streaming speech synthesis with large
  language models, 2024{\natexlab{b}}.
\newblock arXiv:2412.10117.

\bibitem[Geiping et~al.(2025)Geiping, McLeish, Jain, Kirchenbauer, Singh,
  Bartoldson, Kailkhura, Bhatele, and Goldstein]{geiping2025recurrent}
Jonas Geiping, Sean McLeish, Neel Jain, John Kirchenbauer, Siddharth Singh,
  Brian~R. Bartoldson, Bhavya Kailkhura, Abhinav Bhatele, and Tom Goldstein.
\newblock Scaling up test-time compute with latent reasoning: A recurrent depth
  approach, 2025.
\newblock arXiv:2502.05171.

\bibitem[Ho and Salimans(2022)]{ho2022cfg}
Jonathan Ho and Tim Salimans.
\newblock Classifier-free diffusion guidance.
\newblock \emph{arXiv preprint arXiv:2207.12598}, 2022.

\bibitem[{Nari Labs}(2025)]{narilabs2025dia}
{Nari Labs}.
\newblock Dia: A text-to-speech model for dialogue, 2025.
\newblock \url{https://github.com/nari-labs/dia}.

\bibitem[Nguyen et~al.(2023)Nguyen, Kharitonov, Copet, Adi, Hsu, Elkahky,
  Tomasello, Algayres, Sagot, Mohamed, and Dupoux]{nguyen2023dgslm}
Tu~Anh Nguyen, Eugene Kharitonov, Jade Copet, Yossi Adi, Wei-Ning Hsu, Ali
  Elkahky, Paden Tomasello, Robin Algayres, Beno{\^\i}t Sagot, Abdelrahman
  Mohamed, and Emmanuel Dupoux.
\newblock Generative spoken dialogue language modeling.
\newblock \emph{Transactions of the Association for Computational Linguistics},
  11, 2023.

\bibitem[Park and Kim(2019)]{g2pE2019}
Kyubyong Park and Jongseok Kim.
\newblock g2pe: A simple python module for english grapheme to phoneme
  conversion, 2019.
\newblock \url{https://github.com/Kyubyong/g2p}.

\bibitem[Radford et~al.(2019)Radford, Wu, Child, Luan, Amodei, and
  Sutskever]{radford2019gpt2}
Alec Radford, Jeffrey Wu, Rewon Child, David Luan, Dario Amodei, and Ilya
  Sutskever.
\newblock Language models are unsupervised multitask learners, 2019.
\newblock OpenAI technical report.

\bibitem[Radford et~al.(2023)Radford, Kim, Xu, Brockman, McLeavey, and
  Sutskever]{radford2023whisper}
Alec Radford, Jong~Wook Kim, Tao Xu, Greg Brockman, Christine McLeavey, and
  Ilya Sutskever.
\newblock Robust speech recognition via large-scale weak supervision.
\newblock In \emph{Proc. ICML}, 2023.
\newblock arXiv:2212.04356.

\bibitem[Saeki et~al.(2022)Saeki, Xin, Nakata, Koriyama, Takamichi, and
  Saruwatari]{saeki2022utmos}
Takaaki Saeki, Detai Xin, Wataru Nakata, Tomoki Koriyama, Shinnosuke Takamichi,
  and Hiroshi Saruwatari.
\newblock {UTMOS}: {UTokyo-SaruLab} system for {VoiceMOS} challenge 2022.
\newblock In \emph{Proc. Interspeech}, 2022.
\newblock arXiv:2204.02152.

\bibitem[{Sesame}(2025)]{sesame2025csm}
{Sesame}.
\newblock Crossing the uncanny valley of conversational voice, 2025.
\newblock Blog post, 27 Feb 2025,
  \url{https://www.sesame.com/research/crossing_the_uncanny_valley_of_voice}.

\bibitem[Shazeer(2020)]{shazeer2020glu}
Noam Shazeer.
\newblock {GLU} variants improve transformer, 2020.
\newblock arXiv:2002.05202.

\bibitem[Su et~al.(2021)Su, Lu, Pan, Murtadha, Wen, and Liu]{su2021roformer}
Jianlin Su, Yu~Lu, Shengfeng Pan, Ahmed Murtadha, Bo~Wen, and Yunfeng Liu.
\newblock {RoFormer}: Enhanced transformer with rotary position embedding,
  2021.
\newblock arXiv:2104.09864.

\bibitem[Wang et~al.(2023)Wang, Chen, Wu, Zhang, Zhou, Liu, Chen, Liu, Wang,
  Li, He, Zhao, and Wei]{wang2023valle}
Chengyi Wang, Sanyuan Chen, Yu~Wu, Ziqiang Zhang, Long Zhou, Shujie Liu, Zhuo
  Chen, Yanqing Liu, Huaming Wang, Jinyu Li, Lei He, Sheng Zhao, and Furu Wei.
\newblock Neural codec language models are zero-shot text to speech
  synthesizers, 2023.
\newblock arXiv:2301.02111.

\end{thebibliography}

\appendix
\section{Hyperparameters}
\label{app:hparams}

\begin{table}[h]
  \centering
  \caption{Model and training settings.}
  \label{tab:hparams}
  \small
  \renewcommand{\arraystretch}{1.15}
  \begin{tabular}{@{}ll@{}}
    \toprule
    \sffamily Setting & \sffamily Value \\
    \midrule
    \multicolumn{2}{@{}l}{\sffamily\itshape\color{kzgrey} Audio} \\
    Codec & Mimi, 24\,kHz, 12.5 frames/s, first 8 of 32 codebooks \\
    Acoustic delay & 1 frame (codebooks 1--7) \\
    Vocabulary per codebook & 2\,048 codes + GAP (+ BOS as input) \\
    \multicolumn{2}{@{}l}{\sffamily\itshape\color{kzgrey} Temporal transformer} \\
    Layers & prelude 2, core 4 $\times$ 4 loops, coda 2 (20 applications) \\
    Width / heads / KV heads & 2\,048 / 16 / 4 \\
    Feed-forward & SwiGLU, 5\,632 \\
    Positions, norms & RoPE (base $10^4$), RMSNorm, QK-norm \\
    \multicolumn{2}{@{}l}{\sffamily\itshape\color{kzgrey} Depth transformer} \\
    Layers / width / heads / FF & 6 / 1\,024 / 16 / 2\,816 \\
    \multicolumn{2}{@{}l}{\sffamily\itshape\color{kzgrey} Loss} \\
    Weights & CE$_0$ + 0.15 $\sum_{k=1}^{7}$ CE$_k$ + $10^{-4}$ z-loss \\
    \multicolumn{2}{@{}l}{\sffamily\itshape\color{kzgrey} Pretraining} \\
    Window, batch & 2\,048 frames, 128 windows \\
    Optimiser & AdamW, peak $3\cdot10^{-4}$, WSD, decay last 15\%, bf16 \\
    Steps & \stepsPT{} (one epoch) \\
    \multicolumn{2}{@{}l}{\sffamily\itshape\color{kzgrey} Reading stage (main run)} \\
    Text & GPT-2 BPE (50\,257), $\leq$\,96 tokens; phonemes $\leq$\,24 per word \\
    Phoneme encoder & 2 layers, width 256, 4 heads, zero-init output \\
    Sequence, batch & $\leq$\,576 frames, 96 sequences \\
    Learning rates & new $3\cdot10^{-4}$, pretrained $5\cdot10^{-5}$; warm-up 300; decay last 20\% \\
    Regularisation & weight decay 0.1, clip 1.0 \\
    Input dropout & context 0.5, voice prompt 0.25 (independent) \\
    Continuations & pretrained $2\cdot10^{-5}$; new $3\cdot10^{-4}$ (phonemes), $5\cdot10^{-5}$ (norm., lively) \\
    Continuation steps & phonemes 5\,941; norm.\ best at 500 of 3\,000; lively 3\,000 \\
    Prompt distortion & $p{=}0.5$ per prompt; new $5\cdot10^{-5}$; best at 500 of 3\,000 \\
    Manner levels & labelled clips only; new $2\cdot10^{-4}$; level dropout 0.2; 3\,000 steps \\
    \multicolumn{2}{@{}l}{\sffamily\itshape\color{kzgrey} Inference} \\
    Sampling & $T{=}0.8$, top-$k$ 250, all codebooks \\
    Long text & pieces $\leq$\,25 words, each continues the previous audio \\
    Best of $N$ & released 1; benches 5 (pick: Whisper large-v3-turbo; score: large-v3) \\
    Manner level & default level 1, guidance $g{=}3$ on all codebooks \\
    Pause limit & 7 silent frames (0.56\,s) \\
    \bottomrule
  \end{tabular}
\end{table}

\section{Experiment log}
\label{app:log}

The model experiments of \caesura{}, in the order they were run within
each group, with the conclusion recorded when each was closed. Every
experiment fixed its hypothesis, stopping gates and an outcome-to-action
table before it started. Omitted: data collection and source surveys,
listening-only synthesis runs, demo pages and infrastructure.

{\small
\renewcommand{\arraystretch}{1.18}
\setlength{\tabcolsep}{4pt}
\begin{longtable}{@{}>{\sffamily\bfseries\color{kzaccent}}l
                   >{\raggedright\arraybackslash}p{0.33\linewidth}
                   >{\raggedright\arraybackslash}p{0.53\linewidth}@{}}
  \toprule
  \normalfont\sffamily\bfseries\color{kzink}Exp. & \sffamily\bfseries Change & \sffamily\bfseries What we learned \\
  \midrule
  \endfirsthead
  \toprule
  \normalfont\sffamily\bfseries\color{kzink}Exp. & \sffamily\bfseries Change & \sffamily\bfseries What we learned \\
  \midrule
  \endhead
  \bottomrule
  \endfoot

  \multicolumn{3}{@{}l}{\sffamily\itshape\color{kzgrey} v0.1: audio path} \\*
  01 & Own decoder on low-bitrate codes + prosody + voice
     & Keeps words (WER 0.115) and laughter better than a voice-conversion baseline, but the codes lose fillers and laughter; Mimi kept instead. \\

  \multicolumn{3}{@{}l}{\sffamily\itshape\color{kzgrey} v0.1: learning to read} \\*
  02 & Plan model from scratch, $\sim$350\,h transcribed conversation, word cursor
     & WER 0.47 vs.\ 0.13 for codec speech; 0.22 fillers per 100 words vs.\ 1.07. Too little data to learn to read. \\
  03 & + text-free pretraining on $\sim$19\,k\,h conversation (306\,M)
     & Sound (UTMOS 1.83) and fillers, but the text barely steers generation. \\
  07 & Dialogue-model base (483\,M) + phonemes via gated cross-attention + word cursor, read speech
     & WER 0.079 vs.\ 0.023 ceiling after 7\,k steps; UTMOS equal to real speech. Every later v0.1 model grows from it. \\
  08 & Key/value cache in generation
     & One stream 2.2$\times$ faster than real time with the codec decoder on one RTX PRO 6000. \\
  14 & Each paragraph continues the previous one's audio
     & Voice holds across paragraphs: speaker similarity 0.84 between neighbours vs.\ 0.75 for independent paragraphs. \\

  \multicolumn{3}{@{}l}{\sffamily\itshape\color{kzgrey} v0.1: manner} \\*
  09 & + $\sim$300\,h spontaneous speech
     & The model inserts fillers on its own (2.33 per 100 words vs.\ 1.51 in real speech). \\
  12 & + $\sim$900\,h conversational turns, read/spontaneous flag
     & Filler rate matches real speech in conversational voices (0.98$\times$), but read-speech voices stay flat. \\
  16 & Start from the bare base on all spontaneous data
     & Same liveliness, twice the fillers in read-speech voices; reading still weak. \\
  18 & Phoneme cursor instead of word cursor
     & Hard words worse (55\% vs.\ 62\%). Refuted. \\
  19 & Fixed benchmark
     & Sound as real speech (UTMOS 3.61), time to first audio 68\,ms, but WER 0.21. \\
  23 & Per-clip manner level 0/1/2 from verbatim transcripts, 3.8\,k\,h spontaneous
     & WER on read texts 0.044 (was 0.092), hard words 70\% (55\%). \\
  25 & Continued 24\,k steps
     & Fewer failures (6.5\% $\rightarrow$ 3.5\%), mixed WER changes. \\
  26 & Data fixes: no stray openers at level 0, trimmed clip edges
     & With sampling at 0.6, normalisation and best of 3: WER 0.045 at level 0 (real speech 0.060). The v0.1 model. \\

  \multicolumn{3}{@{}l}{\sffamily\itshape\color{kzgrey} v2} \\*
  36 & Text-free pretraining from scratch, looped transformer (515\,M), $\sim$96\,k\,h conversation (82\,k\,h seen), one epoch
     & Held-out CE falls monotonically to 2.976; no memorisation (gap $-0.007$); not saturated. \\
  44 & Reading as prefix LM on conversational pairs (text + prompt + context turn)
     & Early in training both inputs are used (validation gains +0.05 each at step 500); closed, superseded by 45, where single-speaker clips replaced conversational pairs. \\
  45 & Reading on \hSII{}\,h single-speaker clips; independent input dropout; phonemes, normalisation, lively speech, prompt distortion, manner levels with guidance
     & Normalisation fixes hard words; voice prompt used, context turn hardly; pause limit fixes long pauses; level guidance makes the house voice lively. Released model: comparison-set WER \werOursBestFive{} with best of 5. \\
  46 & Same reading stage from the pretrained model and from scratch, 5\,000 steps each
     & Pretrained: lower loss on every codebook and UTMOS +0.9, better with best of 5 on held-out voices; single takes not more accurate. \\
\end{longtable}
}

\end{document}